\documentclass[10pt,twocolumn,letterpaper]{article}

\usepackage[pagenumbers]{cvpr} 
\usepackage{booktabs}
\usepackage{multirow}
\definecolor{cvprblue}{rgb}{0.21,0.49,0.74}
\usepackage[pagebackref,breaklinks,colorlinks,allcolors=cvprblue]{hyperref}

\def\confName{CVPR}
\def\confYear{2027}

\title{FoRSE: Foreground-Guided Residual Spatiotemporal Enhancement for Mitigating Temporal Hallucinations in Video-LLMs}

\author{
\begin{tabular}{@{}c@{\hspace{1.5em}}c@{}}
Nguyen Duc Minh\thanks{Corresponding author: Minh.ND252092M@sis.hust.edu.vn},
Huynh Thi Thanh Binh
&
Vu Tran Xuan, Duc Thang Nguyen
\\
Hanoi University of Science and Technology
&
Hanoi University of Science
\\[10pt]
Vu Minh Hieu Phan
&
Flora D. Salim, Anh-Dung Dinh
\\
University of Adelaide
&
University of New South Wales
\\[8pt]
\multicolumn{2}{c}{
    \small \textbf{Project Page:}
    \url{https://minnd39.github.io/FoRSE/}
}
\end{tabular}
}

\newcommand{\method}{FoRSE}

\begin{document}
\maketitle
\begin{abstract}


Video Large Language Models (Video-LLMs) reliably recognize objects and scenes. Yet they often suffer from temporal hallucinations: they assert temporal information, such as the order or direction of events, that is not supported by the video. Existing training-free approaches either amplify per-frame salient evidence or contrast predictions with those from temporally corrupted videos. They implicitly assume that directing the model to the right regions recovers the correct temporal decision. However, attending to the right regions in a single frame does not automatically transfer to temporal understanding. Our diagnostics show that the final decoding stage has limited ability to retain inter-frame temporal evidence. Analyzing this failure further, we find that the representations at this stage lack most of the temporal evidence. The model also does not read out what little evidence is present when producing the answer. We therefore propose \method{}, a training-free scheme that strengthens the foreground evidence and its temporal change in the visual tokens before they reach the language model. This makes the temporal evidence easier for the model to use when decoding the answer. Without updating any model parameters, \method{} reinforces persistent foreground regions and injects foreground-gated inter-frame feature residuals into the visual representations. Across three backbones (LLaVA-OneVision, Qwen2.5-VL, and LLaVA-Video), \method{} improves average accuracy over the unmodified models in all six backbone-benchmark combinations on VideoHallucer and EventHallusion, with gains of up to 4.38 and 4.59 percentage points, respectively.

\end{abstract}


\begin{figure}[t]
    \centering
    \includegraphics[width=\columnwidth,
                     trim=243pt 65pt 242pt 66pt, clip]
    {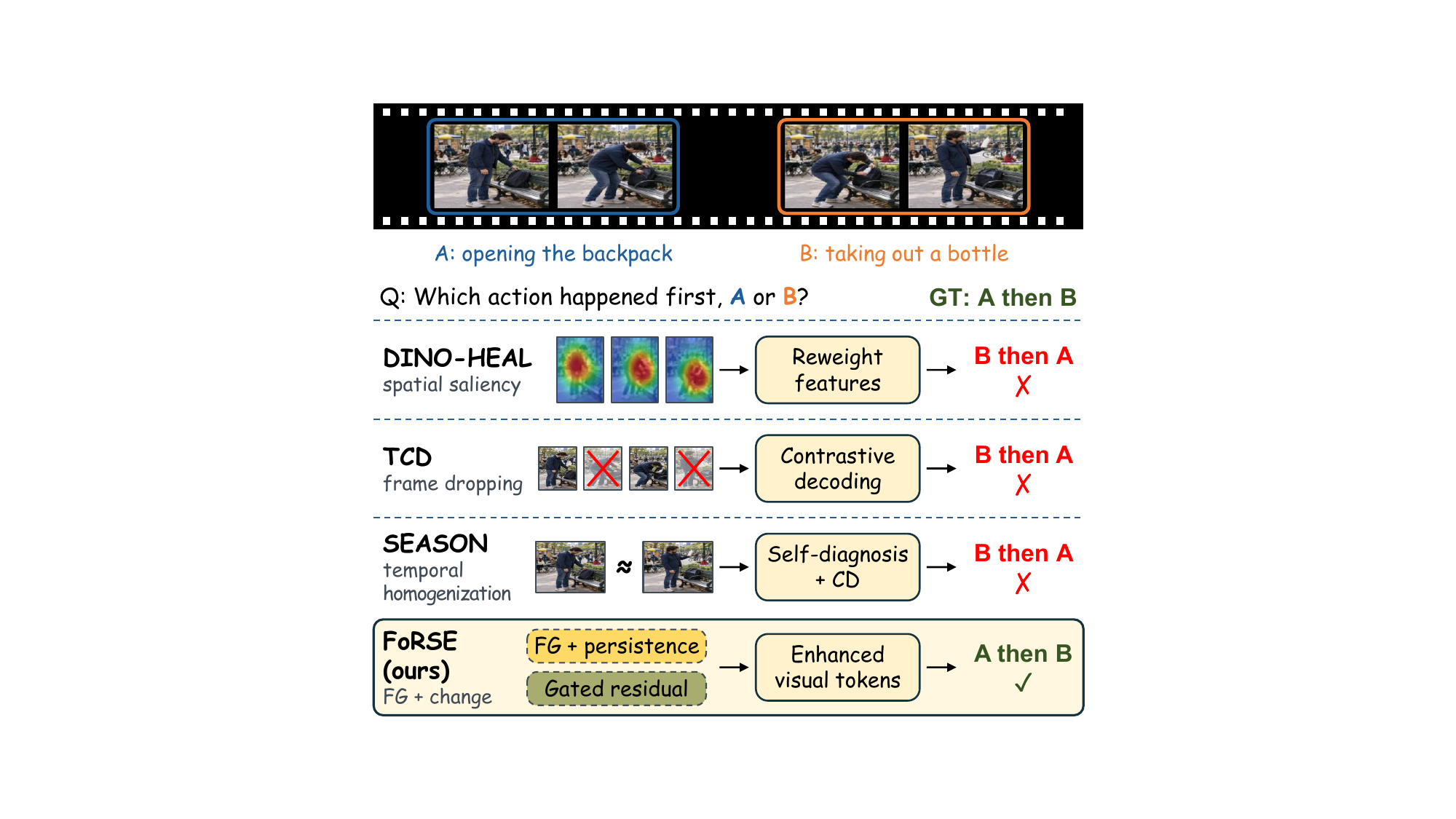}
    \caption{\textbf{Training-free paradigms for mitigating
    video hallucination.}
    DINO-HEAL reweights spatial features.
    TCD and SEASON contrast predictions from original and
    corrupted views.
    FoRSE enhances visual tokens through foreground weighting,
    persistence, and gated temporal differences.
    Heatmaps and outputs are illustrative.}
    \label{fig:method_overview}
    \vspace{-20pt} 
\end{figure}    
\section{Introduction}
\label{sec:introduction}

Vision-language research has moved from single images to video. From image question answering~\citep{antol2015vqa} to video description and question answering~\citep{xu2016msrvtt,yu2019activitynetqa}, and from frame-level features to explicit spatiotemporal modeling~\citep{bertasius2021timesformer}, the task now requires the model to have the ability to track an action across multiple frames rather than only to recognize spatial information within a single frame. Video Large Language Models (Video-LLMs) continue this line~\citep{li2023videochat,bai2025qwen25vl,li2024llavaonevision}. These works support open-ended video dialogue~\citep{maaz2024videochatgpt} and temporal grounding~\citep{ren2024timechat,huang2024vtimellm}, performing well on general video benchmarks~\citep{li2024mvbench,fu2025videomme}. Nevertheless, understanding how visual content changes over time remains a challenge even for state-of-the-art models. On SpookyBench, where information is encoded only in the temporal correlations between noise-like frames, humans exceed 98\% accuracy while current video-language models score 0\%~\citep{upadhyay2026timeblindness}. Conversely, when temporal cues are present but not strictly required, models tend to bypass them: on MotionBench, GPT-4o answering from text alone already reaches 33\% against a 25\% random baseline~\citep{hong2025motionbench}, suggesting that part of the apparent motion understanding reflects language priors rather than evidence read from the video. Together, these failures lead to a persistent phenomenon in video understanding, commonly referred to as hallucination, where the model asserts temporal information that is not present in the video.

Figure~\ref{fig:method_overview} illustrates the failure mode we target: although both actions are visually recognizable, the model incorrectly predicts that taking out a bottle (B) precedes opening the backpack (A). This error highlights a gap between recognizing individual events and reasoning about their temporal relationships. Existing training-free methods address only part of this problem. Feature reweighting methods, such as DINO-HEAL~\citep{li2025vidhalluc}, emphasize salient regions within individual frames. However, highlighting the backpack and bottle does not explicitly encode how their states change across frames or which action occurs first. Contrastive decoding methods, such as TCD~\citep{zhang2024eventhallusion} and SEASON~\citep{wu2026season}, adjust output predictions using temporally corrupted views. Although these methods can improve temporal decisions, they do not directly strengthen the inter-frame evidence represented in the original visual tokens.


To examine how Video-LLMs use this evidence, we analyze their visual inputs and internal states (\cref{sec:diagnosis}) and make three observations. \textit{First}, in our diagnostic setting, when the model answers correctly it (1) places more attention on the foreground than when it answers incorrectly, and (2) keeps that attention more consistent across frames~(F1). \textit{Second}, the visual tokens describe each frame on its own. For example, the first group of tokens describes ``\textit{an upright cup}'', a later group says ``\textit{a cup on its side}'', but no token ever says ``\textit{the cup fell}''. The language model is handed the before and the after and left to notice the difference by itself (F2). \textit{Third}, motion direction is at best weakly encoded in the internal representations and is not substantially used for the final decision (F3).

Motivated by this analysis, we propose \method{}~(\cref{fig:method_overview}), a training-free scheme that makes the foreground and its change over time
explicit in the visual embedding space. It combines instantaneous foreground weighting with a persistence signal that emphasizes spatial regions repeatedly identified as foreground across sampled frames. It also injects foreground-gated inter-frame feature residuals, computed at the same spatial positions across adjacent sampled frames after any backbone-specific temporal merging. These residuals provide a coarse proxy for foreground temporal variation without explicitly establishing same-object correspondence. The combined representation is passed to the language model without updating model parameters or introducing additional decoding branches.

Our contributions are summarized as follows:
\begin{itemize}
\item Analysis of how foreground attention and temporal-order information relate to temporal prediction errors in Video-LLMs.
\item \textbf{\method{}}, a training-free visual-embedding intervention that combines cross-frame foreground persistence weighting with foreground-gated inter-frame feature residuals.
\item Evaluation on three Video-LLM backbones, where \method{} improves benchmark-average accuracy over the unmodified models in all six backbone–benchmark combinations, with gains of up to $4.38$ percentage points on VideoHallucer and $4.59$ percentage points on EventHallusion. 
\end{itemize}



\vspace{-1\baselineskip}
\section{Related Work}
\label{sec:related_work}

\subsection{Video Hallucination Benchmarks}
\label{subsec:benchmarks}

Several benchmarks probe different aspects of temporal failure in
Video-LLMs. VidHalluc~\citep{li2025vidhalluc} tests hallucinated actions,
event order, and scene transitions. VideoHallucer~\citep{wang24videohallucer}
separates intrinsic errors, such as wrong object relations, timing, or
details, from extrinsic ones. EventHallusion~\citep{zhang2024eventhallusion}
asks about events under misleading or composite prompts.
TempCompass~\citep{liu2024tempcompass} removes appearance cues by
contrasting videos that differ in only one temporal property.
MotionBench~\citep{hong2025motionbench} evaluates fine-grained motion
across six question types, on which current models remain weak. It
attributes this gap partly to per-frame feature compression and adds a
trained fusion module to the visual encoder. Together, these benchmarks
suggest that errors arise less from recognizing objects than from
tracking how they change. We target this setting without training.

\subsection{Hallucination Mitigation Methods}

\textbf{Image-level mitigation.} Early work on image LVLMs attributes hallucination to over-reliance on language priors~\citep{gunjal2024detecting,liu2024lrv}. Training-based methods improve grounding with robust instruction data~\citep{liu2024lrv} or fine-grained human feedback~\citep{yu2024rlhfv}, while training-free methods intervene at decoding time via visual contrastive decoding~\citep{vcd}, over-trust penalties~\citep{huang2024opera}, attention calibration~\citep{woo2024avisc}, or detector-based guidance~\citep{zhao2024marine}. Designed for static images, they do not model cross-frame changes and remain insufficient for temporal hallucination in videos~\citep{li2025vidhalluc,wang24videohallucer}.

\textbf{Training-free video methods.}
Several works extend inference-time mitigation to Video-LLMs~\citep{qi2025improve}. Most rely on contrastive decoding and differ in how the negative evidence is built: temporal downsampling in TCD~\citep{zhang2024eventhallusion}, forward--reversed motion elimination in MotionCD~\citep{kong2025mhbench}, model-guided object-level counterfactuals in MACD~\citep{xiao2026macd}, temporally homogenized and spatially perturbed negatives with self-diagnostic weights in SEASON~\citep{wu2026season}, and modality-aware masking for audio-visual inputs in AVCD~\citep{jung2025avcd}. Other methods act on visual evidence or response selection: DINO-HEAL~\citep{li2025vidhalluc} reweights features by DINOv2 saliency~\citep{dinov2}, MotionSight~\citep{du2025motionsightboostingfinegrainedmotion} highlights motion through visual prompts, and SmartSight~\citep{sun2026smartsight} stops decoding on hallucination-prone responses. These methods either adjust output distributions with altered inputs or emphasize evidence within individual frames. Section~\ref{sec:diagnosis} examines these limitations, while Section~\ref{sec:METHOD} introduces FoRSE to address them by enhancing projected visual tokens with foreground-gated inter-frame residuals, without requiring object tracking or additional decoding branches.

\textbf{Training-based video methods.}
Training-based approaches improve temporal grounding through architectural adaptation and representation alignment \citep{ma2024vistallama,bae2025mashvlm,dang2025mma}, preference optimization \citep{ding2025pamivdpo,huang2025vistadpo,li2025tpo,sarkar2025rrpo}, reinforcement learning \citep{xue2025arrowr,li2025videohallu}, or learned activation interventions \citep{cai2025taae}. These approaches require additional training or adaptation. \method{} complements them by enhancing the visual evidence supplied to a frozen Video-LLM at inference time.
\section{Problem Formulation and Analysis}
\label{sec:diagnosis}

\subsection{Problem Formulation}
\label{sec:problem}

We aim to reduce temporal hallucinations by enhancing the visual evidence available to a frozen Video-LLM. Given a video $X$ and a question $Q$, the model extracts visual features $V$ and generates an answer conditioned on $(V,Q)$. Our method modifies $V$ using foreground information and temporal changes, without updating the model parameters.

To identify the factors associated with temporal errors, we examine three aspects of video understanding: (F1) attention to salient foreground regions, (F2) integration of object-state changes across frames, and (F3) the use of motion information in answer generation. 
\vspace{-10pt}

\subsection{Attention to salient foreground}
\label{sec:diag1}

\begin{figure*}[t]
    \centering
    \includegraphics[width=\textwidth]
    {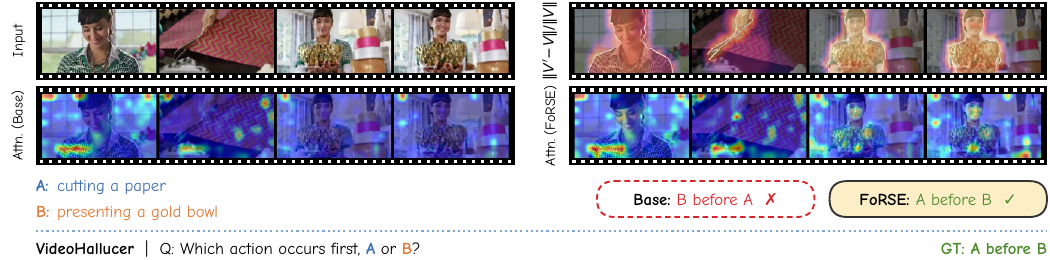}
\caption{\textbf{Inter-frame object state is not made explicit (F2).}
Left: the base model's attention spreads over the background, misses the
transition from the scissors (A) to the bowl (B), and answers
``B before A''. Right: \method{} modifies only the visual tokens, yet
attention concentrates more on the foreground and the answer becomes
correct.}
    \label{fig:diag}
    \vspace{-8pt}
\end{figure*}

Temporal reasoning depends on identifying objects and tracking their changes across frames. However, Video-LLMs may distribute attention toward background regions while overlooking the salient objects that provide essential temporal evidence. We investigate this behavior using LLaVA-OV-7B on $600$ VidHalluc TSH questions. Assuming that foreground regions contain task-relevant objects, we use BiRefNet to estimate a foreground mask for each frame. 


We characterize foreground attention using three metrics. For a video with
$T$ frames, let $\bar a_t^f$ and $\bar a_t^b$ denote the mean attention per
token over the salient foreground and background regions of frame $t$,
respectively, and let $\mathbb{E}_t$ denote the average over the frames in
which both regions are nonempty. The three metrics are the bad-frame ratio
$R_{\text{bad}}$, the fraction of frames in which the foreground receives
less attention per token than the background; the foreground-to-background
ratio $D_{\text{fg}}$, the geometric mean of $\bar a_t^f/\bar a_t^b$ over
frames; and the mean foreground attention $\bar A_{\text{fg}}$:
\begin{equation}
\label{eq:foreground_attention}
\begin{gathered}
R_{\mathrm{bad}}=
\mathbb E_t[\mathbb{1}(\bar a_t^f<\bar a_t^b)],
\quad
D_{\mathrm{fg}}
=
\exp\left(
\mathbb E_t\left[
\log\frac{\bar a_t^f+\epsilon}
          {\bar a_t^b+\epsilon}
\right]
\right),
\\[5pt]
\bar A_{\mathrm{fg}}=\mathbb E_t[\bar a_t^f].
\end{gathered}
\end{equation}
Here, $\mathbb{1}[\cdot]$ is the indicator function.
Appendix~\ref{sec:supp_f1} provides implementation
details.

\begin{table}[t]
\centering
\caption{\textbf{Foreground-attention diagnostics (F1).}
$\Delta$ denotes Correct minus Wrong.
Lower bad-frame ratios and higher foreground-attention
metrics indicate stronger foreground attention.}
\label{tab:diag_f1}
\scriptsize
\setlength{\tabcolsep}{4pt}
\renewcommand{\arraystretch}{1.08}
\begin{tabular}{@{}lrrr@{}}
\toprule
Metric & Wrong & Correct & $\Delta$ \\
\midrule
Bad-frame ratio
& 62.77\% & 50.41\% & $-12.36$ pp \\
FG/BG ratio $D_{\mathrm{fg}}$
& 0.8711 & 0.9460 & $+0.0749$ \\
Mean foreground attention
& 0.0159 & 0.0468 & $+0.0309$ \\
\bottomrule
\end{tabular}
\vspace{-12pt}
\end{table}

As shown in Table~\ref{tab:diag_f1}, incorrect predictions have a higher bad-frame ratio than correct predictions ($62.77$\% vs.\ $50.41$\%). The other two metrics agree: correct predictions achieve a higher $D_{\mathrm{fg}}$ ($0.9460$ vs.\ $0.8711$) and receive about three times more mean foreground attention ($0.0468$ vs.\ $0.0159$). In this setting, temporal errors are associated with reduced attention to salient foreground regions. This observation motivates reweighting the visual tokens by foreground occupancy.


\subsection{Missing Inter-Frame Object State}
\label{sec:diag2}



Section \ref{sec:diag1} associated temporal errors to insufficient attention to the salient foreground. Attention alone, however, cannot be the whole story: a model may attend to the relevant object in every frame and still fail to relate its states across frames, missing the change that determines the answer. We refer to these two failure modes as \emph{mislocated attention} and \emph{uncompared states}.

A per-category breakdown of the base models shows that a temporal deficit persists even where appearance-based questions are handled well. Among the content-dependent VideoHallucer subsets, TPH is the weakest for Qwen2.5-VL-7B ($46.02\%$) and LLaVA-Video-7B ($59.09\%$; \cref{tab:main_results}). On MotionBench, Qwen2.5-VL-7B scores $78.84\%$ on motion-related objects but $43.74\%$ on action order and $28.25\%$ on repetition count, near chance (\cref{tab:qwen_motion_categories}). This gap does not identify the failure mode, so we examine where the model attends across frames (\cref{sec:diag1,sec:diag2}) and whether it responds to temporal order on time-reversed TempCompass clips (\cref{sec:temporal_probe}, \cref{tab:diag_f3}).

We visualize the last-layer answer-to-visual attention across successive frames (Figure~\ref{fig:diag}). In correct predictions, attention often follows the relevant objects across successive frames. In incorrect predictions, attention can concentrate on early frames or on unrelated regions, so the state transitions that determine the answer receive little attention. These findings suggest that attending to the foreground does not ensure that its changes over time are reflected in the prediction. Reweighting the tokens by foreground occupancy, as motivated in Section 3.2, may therefore be insufficient on its own. These observations further motivate sharing foreground information across frames and adding inter-frame feature differences, so that object-state transitions become explicit in the visual tokens.

\subsection{Motion Information and Answer Generation}
\label{sec:temporal_probe}


Sections~\ref{sec:diag1} and~\ref{sec:diag2} examine whether the model attends to
the evidence of temporal change. A complementary question remains: do the
internal representations respond to temporal order, and can motion direction be
read from them? The analysis below uses Qwen2.5-VL-7B-Instruct on the
horizontal-direction questions of TempCompass, with 32 uniformly sampled frames
per video. The set contains 136 questions, split by source video into 80
training and 56 test questions (160 and 112 samples, respectively, including
reversed clips). Each reversed clip is assigned to the same split as its
original, which prevents source-level leakage.

Binary linear probes are fit to two representations inside the language model:
$D$, the mean difference between adjacent frames of object-pooled hidden states
at the visual-token positions, and $Z$, the final-layer hidden state of the last
prompt token from which the answer is predicted (the \emph{decision state}). For
each input condition, the probes are refitted on the training sources and
evaluated on the held-out sources.

\begin{table}[!t]
\centering
\caption{\textbf{Temporal diagnostics on TempCompass.}
Results are macro-averaged over source videos.
\#Src and \#Q denote held-out source videos and questions.
(a) Reversal flip rate measures temporal sensitivity,
not prediction correctness.
(b) Horizontal direction accuracy under input controls.
Probes are fitted independently using source-disjoint splits.
$D$ and $Z$ denote visual-difference and decision-state
probes, respectively; (b) uses the final layer for $Z$.}
\label{tab:diag_f3}

\vspace{2pt}
\scriptsize
\setlength{\tabcolsep}{4pt}
\renewcommand{\arraystretch}{1.12}

\begin{tabular*}{\columnwidth}{
@{\extracolsep{\fill}}lccccc@{}
}
\toprule
& \textbf{\#Src}
& \textbf{\#Q}
& \textbf{$D$}
& \textbf{$Z$}
& \shortstack{\textbf{Video-}\\\textbf{LLM}} \\
\midrule

\multicolumn{6}{@{}l}{
\textit{(a) Reversal flip rate (\%)}
} \\
Horizontal & 7 & 56 & 50.0 & 10.7 & 15.0 \\
Vertical   & 4 & 19 & 50.0 & 12.5 & 31.3 \\
Depth      & 5 & 40 & 80.0 &  4.0 & 22.7 \\
Rotation   & 4 & 28 & 75.0 & 12.5 &  6.3 \\

\midrule

\multicolumn{6}{@{}l}{
\textit{(b) Horizontal direction accuracy (\%)}
} \\
Original   & 7 & 56 & 51.4 & 59.3 & 50.0 \\
Shuffled   & 7 & 56 & 28.6 & 55.0 & 43.6 \\
Static     & 7 & 56 & 51.4 & 48.2 & 44.6 \\
\bottomrule
\end{tabular*}

\vspace{-18pt}
\end{table}

The reversal flip rate is the percentage of test questions on which a
probe changes its prediction when the clip is reversed. Because reversal
also reverses the correct answer, a predictor that is always correct
flips on every question; a predictor at chance flips on about half, so
the flip rate measures sensitivity to reversal rather than correctness. On all four direction axes (\cref{tab:diag_f3}a), the decision-state probe almost never flips ($4.0$-$12.5\%$), indicating that the decision state is largely invariant to temporal order. The visual-difference probe flips at $50.0$-$80.0\%$, but a probe at chance would produce the same rate, so this is not evidence of encoded direction.

Accuracy on the horizontal axis makes the point directly (\cref{tab:diag_f3}b). The visual-difference probe is at chance on original and static inputs ($51.4\%$) and below chance when frames are shuffled ($28.6\%$). The decision-state probe reaches $59.3\%$ against the model's own answer accuracy of $50.0\%$. Motion direction is therefore at best weakly encoded, and what little is present does not reach the answer (F3). A concurrent study~\cite{lee2026whichway} also reports near-chance answers on direction questions while decoding direction from the visual tokens of LLaVA-Video on synthetic videos, and finds that the signal weakens with visual complexity, consistent with the low decodability observed here on real videos.

F3 motivates a simple design choice. Rather than relying on the model to extract inter-frame change from the visual tokens, \method{} adds this change to the tokens explicitly: it computes differences between adjacent visual features and adds their foreground-gated, norm-matched residuals to the original tokens (Sec.~\ref{sec:temporal}). 


\section{Methodology}
\label{sec:METHOD}

\begin{figure*}[t]
    \centering
    \includegraphics[width=\textwidth]{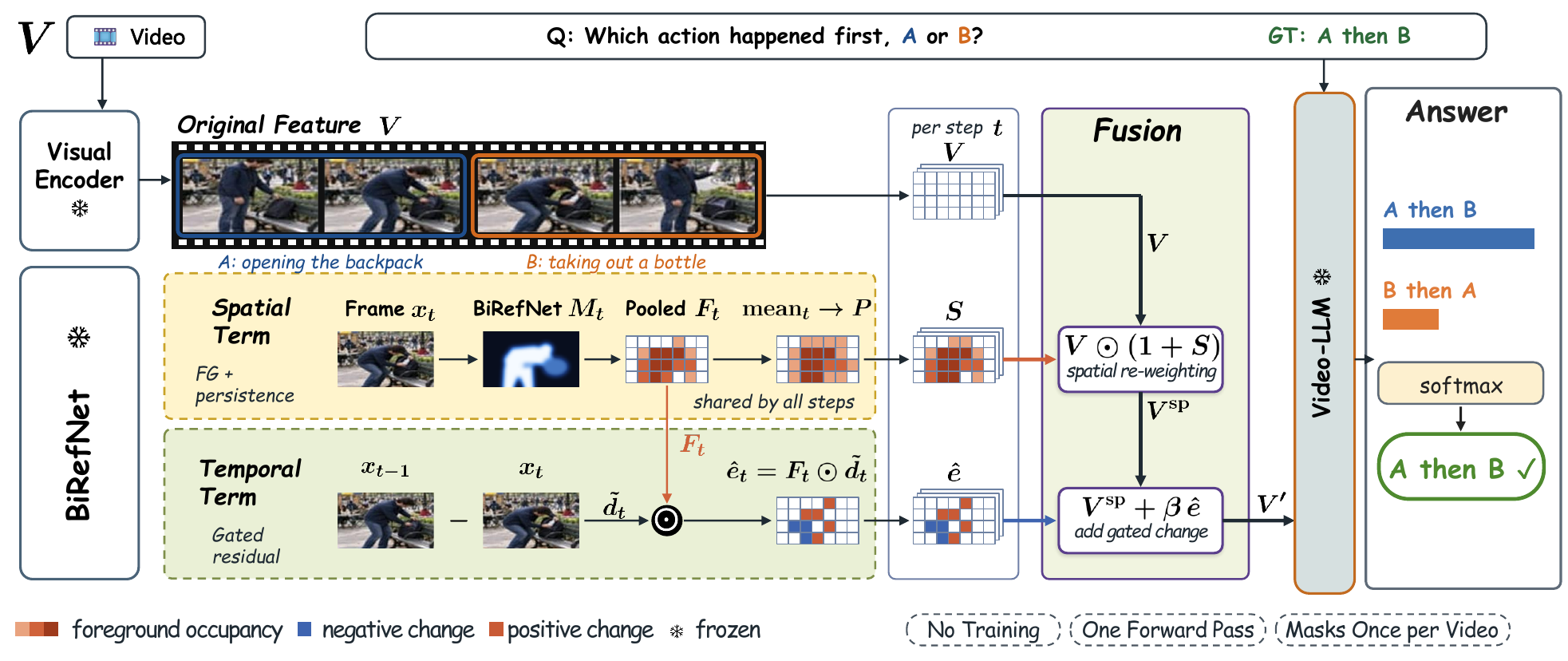}
\caption{Overview of \method{}. Sampled frames are processed by BiRefNet
and the frozen visual pipeline to obtain foreground occupancy $F$ and
projected visual tokens $V$. The foreground map and its temporal average
$P$ scale the tokens to give $V^{\mathrm{sp}}$. Adding the
foreground-gated temporal residual gives $V'=V^{\mathrm{sp}}+\beta\hat{e}$,
without parameter updates.}
\label{fig:method_overview_1}
\vspace{-14pt}
\end{figure*}

In our diagnostic setting, temporal errors are associated with weaker foreground attention (F1); the visual tokens do not explicitly represent inter-frame object change (F2); and the visual representations are sensitive to temporal order without exposing motion direction (F3). \method{} modifies the visual tokens before they enter the frozen language model. We estimate token-level foreground occupancy (\cref{sec:fg}), rescale the visual tokens by this occupancy, motivated by F1 (\cref{sec:spatial}), and add an inter-frame residual, motivated by F2 and F3 (\cref{sec:temporal}). \cref{sec:fusion} combines the two terms.

\subsection{Foreground Occupancy Map}
\label{sec:fg}
In the diagnostic setting of \cref{sec:diag1} correct temporal predictions are associated with stronger and more consistent foreground attention across frames (F1), suggesting that foreground regions carry relevant temporal evidence. To decide which tokens to enhance, we need to know how much of each token shows foreground. We obtain binary foreground masks with BiRefNet~\citep{zheng2024birefnet}, an off-the-shelf segmentation model, and map them onto the token grid of the backbone. Each mask is resized to the input resolution of the visual encoder and averaged over the pixels covered by each token; for backbones that merge adjacent frames into one temporal step, we also average over the merged frames. The result is the foreground occupancy $F\in[0,1]^{T\times P}$, where $F_{t,p}$ is the fraction of token $(t,p)$ covered by foreground.

\subsection{Persistence-Guided Spatial Enhancement}
\label{sec:spatial}

Motivated by F1, the spatial term scales each visual token according to its foreground occupancy. A frame-wise gain $\alpha F_{t,p}$ scales the tokens at the positions that the foreground occupies at step $t$. A mask can, however, miss an object at some steps, and the frame-wise gain then drops for that object exactly at those steps. To stabilize the gain, we use the persistence map
\begin{equation}
  P_p=\frac{1}{T}\sum_{t=1}^{T}F_{t,p},
  \label{eq:persist}
  \vspace{-6pt}
\end{equation}
which assigns a shared gain to positions that the foreground occupies frequently over the clip.

The two gains play complementary roles. The frame-wise gain treats each frame in isolation: a frame is weighted only where its own mask places the subject, and it receives no information about where the subject appears in the other frames. Because the masks are computed independently, the gain also weakens wherever the mask of a frame covers the subject only partially.

The persistence gain $\alpha_s P_p$ shares foreground information across frames. Because $P_p$ (Eq. 2) averages the occupancy over the clip, it is nonzero at every position the foreground covers at some step, and it grows with the number of steps the foreground stays there. The same gain is applied to that position in every frame. Each frame is therefore emphasized not only where the subject currently is, but also at the positions it occupies in the other frames, for instance along the path of a moving hand. All frames thus share a common spatial support for the subject, and a frame whose mask is incomplete still inherits the foreground information of the others. Since $P_p$ is computed per position, this propagation requires no tracking of the subject. We combine the two gains as

\vspace{-0.5cm} 
\begin{equation}
  S_{t,p} = \alpha F_{t,p} + \alpha_s P_p,
  \qquad
  V^{\mathrm{sp}}_{t,p} = (1+S_{t,p})V_{t,p},
  \label{eq:spatial}
  \vspace{-3pt}
\end{equation}
where $\alpha,\alpha_s\geq0$ control the frame-wise and persistence-based gains, respectively.

\subsection{Foreground-Gated Temporal Residual}
\label{sec:temporal}

The spatial term depends on where the foreground is, but not on how it differs from one frame to the next, which F2 identifies as missing. $V^{\mathrm{sp}}_{t,p}$ depends only on $V_{t,p}$, $F_{t,p}$, and $P_p$, and $P_p$ does not depend on the order of the steps. Permuting the temporal steps of $V$ and $F$ therefore permutes $V^{\mathrm{sp}}$ in the same way, so the spatial term carries no information about how the foreground changes between steps. F3 shows that the visual tokens respond to temporal order but do not expose direction to a linear probe. We therefore add the inter-frame change to the tokens directly, through a residual computed from adjacent steps in three stages:
\vspace{-6pt}
\begin{equation}
\begin{gathered}
\underbrace{d_{t,p} = V_{t,p} - V_{t-1,p}}_{\text{(a) temporal difference}}
\qquad
\underbrace{\tilde{d}_{t,p} = \frac{d_{t,p}}{\lVert d_{t,p}\rVert_2 + \epsilon}\,\big\lVert V_{t,p}\big\rVert_2}_{\text{(b) norm matching}}, \\
\underbrace{\hat{e}_{t,p} = F_{t,p}\,\tilde{d}_{t,p}}_{\text{(c) foreground gating}},
\end{gathered}
\label{eq:temporal}
\end{equation}
with $d_{1,p}=0$, so the first step receives no injection.

To expose how the foreground changes over time, we start from the temporal difference $d_{t,p}$, which captures the feature change at a fixed spatial position between adjacent steps. Applying this difference directly is problematic because its magnitude can vary substantially across tokens: a fixed coefficient applied to $d_{t,p}$ would alter some tokens strongly and others negligibly. Norm matching addresses this scale imbalance by preserving the direction of the change while rescaling its magnitude to approximately $\lVert V_{t,p}\rVert_2$ (for $\lVert d_{t,p}\rVert_2\gg\epsilon$), so that a shared coefficient $\beta$ controls the magnitude of the residual relative to each token. The difference is also nonzero in the background, where it may reflect changes unrelated to the foreground subject. Foreground gating therefore restricts the change to the foreground: it scales the residual by occupancy, attenuates it on partially occupied tokens, and suppresses it where occupancy is zero. Each foreground token thus carries its own visual content together with the inter-frame difference, which makes the temporal change of the foreground explicit in the input of the language model.

Except for the first step, every step receives this feature-level temporal-change signal, so the signal is available in the input regardless of which frames the model relies on. The residual is computed from the visual tokens that the model already produces, so it requires no additional Video-LLM forward pass, no optical flow, and no tracking. Beyond the segmentation model, its cost consists of pooling the masks onto the token grid and computing the residual, both of which are lightweight. The residual also requires no training, and its formulation is the same for every backbone; only the mapping from masks to the token layout depends on how each backbone pools and merges its tokens.

\subsection{Fusion}
\label{sec:fusion}

The two terms are combined additively:
\begin{equation}
  V'_{t,p} = V^{\mathrm{sp}}_{t,p} + \beta\,\hat{e}_{t,p},
  \label{eq:fusion}
\end{equation}
where $\beta\geq0$ controls the strength of the temporal residual. The spatial term rescales each token, whereas the residual adds a vector that encodes the change of the foreground since the previous step. Both are computed from the original tokens $V$, so the residual does not depend on the spatial gains, and each term can be adjusted through its own coefficients.

The enhanced tokens $V'$ replace the projected visual tokens at the input of the language model, at the same positions in the token sequence; the text tokens and all model weights are left unchanged. For $\alpha=\alpha_s=\beta=0$, $V'=V$, and \method{} reduces exactly to the original model. The foreground masks are computed once per video, and the enhancement requires a single forward pass of the Video-LLM. 
\section{Experiments }\label{sec:exp}
\subsection{Setup}
\textbf{Benchmarks and evaluation metrics.}
We evaluate on VideoHallucer~\citep{wang24videohallucer} and EventHallusion~\citep{zhang2024eventhallusion}. VideoHallucer counts a prediction as correct only if both the basic question and its hallucination counterpart are answered correctly. We use MotionBench~\cite{hong2025motionbench} to
examine fine-grained motion understanding, and
Video-MME~\cite{fu2025videomme} to check
that the enhancement does not degrade general video understanding.
Both report multiple-choice accuracy.

\textbf{Model architectures and implementation.} Our experiments cover three Video-LLM backbones: Qwen2.5-VL-7B-Instruct~\citep{bai2025qwen25vl}, LLaVA-OneVision-7B~\citep{li2024llavaonevision}, and LLaVA-Video-7B~\citep{zhang2024llavavideo}. All methods use 8 uniformly sampled frames per video (16 on MotionBench) and greedy decoding. Foreground regions are identified using BiRefNet~\citep{zheng2024birefnet}. Further implementation details are provided in Appendix~\ref{sec:Implementation}.

\textbf{Comparison methods.}
We compare \method{} against three representative training-free approaches: TCD~\citep{zhang2024eventhallusion}, DINO-HEAL~\citep{li2025vidhalluc}, and SEASON~\citep{wu2026season}.

\subsection{Main results}

\textbf{Hallucination Benchmark Evaluation.}

\begin{table*}[t]
\centering
\small
\caption{Evaluation on VideoHallucer and EventHallusion with different Video-LLMs as backbones. AVG is the mean of the five VideoHallucer tasks or three EventHallusion subsets, computed from the displayed scores. Within each backbone, bold marks the best score per column and underline the second-best distinct score; ties share formatting.}
\label{tab:main_results}
\resizebox{0.95\textwidth}{!}{%
\begin{tabular}{lrrrrrrrrrr}
\toprule
Model
& \multicolumn{6}{c}{VideoHallucer}
& \multicolumn{4}{c}{EventHallusion} \\
\cmidrule(lr){2-7}
\cmidrule(lr){8-11}
& ORH & TPH & SDH & EFH & ENFH & AVG
& ENTIRE & MISLEADING & MIX & AVG \\
\midrule

LLaVA-OV-7B~\cite{li2024llavaonevision}
& 50.00 & 45.45 & 43.50 & \underline{15.00} & 48.50 & 40.49
& \underline{50.00} & 85.29 & 41.97 & 59.09 \\
+TCD~\cite{zhang2024eventhallusion}
& 48.50 & 46.02 & \underline{44.50} & \underline{15.00}
& \underline{53.00} & \underline{41.40}
& 49.12 & 87.25 & 43.01 & 59.79 \\
+DINO-HEAL~\cite{li2025vidhalluc}
& \underline{51.00} & 43.75 & 44.00 & 12.50 & 52.50 & 40.75
& 48.25 & \underline{88.24} & 40.93 & 59.14 \\
+SEASON~\cite{wu2026season}
& \underline{51.00} & \underline{47.16} & 43.50 & \textbf{17.50}
& 47.50 & 41.33
& \underline{50.00} & 87.25 & \textbf{48.70} & \underline{61.98} \\
Our Method
& \textbf{54.50} & \textbf{48.86} & \textbf{52.00} & \underline{15.00}
& \textbf{54.00} & \textbf{44.87}
& \textbf{52.63} & \textbf{89.22} & \underline{46.63} & \textbf{62.83} \\

\midrule

Qwen2.5-VL-7B~\cite{bai2025qwen25vl}
& 64.50 & 46.02 & 63.00 & 24.50 & \underline{57.00} & 51.00
& 64.04 & 87.25 & 40.93 & 64.07 \\
+TCD~\cite{zhang2024eventhallusion}
& 64.00 & 46.59 & 67.00 & \underline{25.00} & 55.00 & 51.52
& 60.53 & 85.29 & 40.41 & 62.08 \\
+DINO-HEAL~\cite{li2025vidhalluc}
& \underline{65.50} & \textbf{48.86} & \underline{69.00}
& 24.50 & \underline{57.00} & \underline{52.97}
& 64.04 & 89.22 & 43.01 & 65.42 \\
+SEASON~\cite{wu2026season}
& 60.50 & \underline{47.73} & 63.00 & 22.50 & 47.00 & 48.15
& \underline{65.79} & \underline{91.18} & \textbf{53.89} & \textbf{70.29} \\
Our Method
& \textbf{66.00} & \underline{47.73} & \textbf{71.50}
& \textbf{27.50} & \textbf{58.50} & \textbf{54.25}
& \textbf{66.67} & \textbf{92.16} & \underline{47.15}
& \underline{68.66} \\

\midrule

LLaVA-Video-7B~\citep{zhang2024llavavideo}
& \underline{66.00} & \underline{59.09} & 64.00 & 14.50
& \underline{52.50} & \underline{51.22}
& \underline{58.77} & \textbf{92.16} & 44.56 & 65.16 \\
+TCD~\cite{zhang2024eventhallusion}
& 65.50 & 56.82 & 62.50 & 15.00 & \underline{52.50} & 50.46
& 57.89 & \textbf{92.16} & 47.15 & 65.73 \\
+DINO-HEAL~\cite{li2025vidhalluc}
& 64.50 & 56.82 & \textbf{66.50} & 12.50 & 51.50 & 50.36
& 54.39 & \textbf{92.16} & 40.93 & 62.49 \\
+SEASON~\cite{wu2026season}
& 65.50 & 53.41 & 55.50 & \textbf{18.50} & 48.00 & 48.18
& 54.39 & \underline{89.22} & \textbf{56.99}
& \underline{66.87} \\
Our Method
& \textbf{68.00} & \textbf{68.75} & \underline{64.50}
& \underline{17.50} & \textbf{55.50} & \textbf{54.85}
& \textbf{62.28} & \textbf{92.16} & \underline{47.67}
& \textbf{67.37} \\

\bottomrule
\end{tabular}%
}
\vspace{-8pt}
\end{table*}

\begin{table*}[!t]
\centering
\small
\caption{
Accuracy (\%) on MotionBench and Video-MME.
MotionBench AVG is the unweighted mean of its six categories.
Best results are in \textbf{bold}, and second-best are \underline{underlined}.
}
\label{tab:qwen_motion_categories}

\setlength{\tabcolsep}{4pt}
\renewcommand{\arraystretch}{1.05}

\resizebox{0.95\textwidth}{!}{%
\begin{tabular}{lrrrrrrrr}
\toprule
Method
& \multicolumn{7}{c}{MotionBench}
& Video-MME \\
\cmidrule(lr){2-8}

& \shortstack{Action\\Order}
& \shortstack{Camera\\Motion}
& \shortstack{Location-related\\Motion}
& \shortstack{Motion\\Recognition}
& \shortstack{Motion-related\\Objects}
& \shortstack{Repetition\\Count}
& AVG
& \\

\midrule

Qwen2.5-VL-7B~\cite{bai2025qwen25vl}
& 43.74
& 51.42
& \underline{59.34}
& 61.23
& 78.84
& 28.25
& 53.80
& 52.33 \\

+DINO-HEAL
& 45.03
& \underline{52.73}
& \textbf{59.52}
& \underline{62.72}
& 78.84
& \underline{29.00}
& \underline{54.64}
& \textbf{53.15} \\

+TCD
& 43.35
& \underline{52.73}
& 58.79
& 61.37
& \textbf{78.99}
& 28.50
& 53.96
& 51.37 \\

+SEASON
& \textbf{46.60}
& 45.19
& 55.86
& 54.26
& 70.72
& \underline{29.00}
& 50.27
& 52.33 \\

\midrule

Our Method
& \underline{45.55}
& \textbf{54.24}
& \textbf{59.52}
& \textbf{64.10}
& \underline{78.95}
& \textbf{30.00}
& \textbf{55.39}
& \underline{52.52} \\

\bottomrule
\end{tabular}%
}
\vspace{-8pt}
\end{table*}
Table~\ref{tab:main_results} compares \method{} with TCD~\cite{zhang2024eventhallusion}, DINO-HEAL~\cite{li2025vidhalluc}, and SEASON~\cite{wu2026season} on three 7B backbones: LLaVA-OV~\cite{li2024llavaonevision}, Qwen2.5-VL~\cite{bai2025qwen25vl}, and LLaVA-Video~\cite{zhang2024llavavideo}. \method{} is the only method that improves both benchmarks on every backbone, raising the VideoHallucer AVG by $4.38$, $3.25$, and $3.63$ points and the EventHallusion AVG by $3.74$, $4.59$, and $2.21$ points, respectively.

\noindent\textbf{VideoHallucer.} \method{} achieves the best AVG on all three backbones. The largest gains are on TPH (up to $+9.66$, LLaVA-Video) and SDH ($+8.50$ on LLaVA-OV and Qwen2.5-VL). EFH, which depends on world knowledge rather than visual evidence, remains low for all methods. SEASON, the strongest baseline on EventHallusion, lowers the VideoHallucer AVG on Qwen2.5-VL and LLaVA-Video by $2.85$ and $3.04$ points.

\noindent\textbf{EventHallusion.} \method{} achieves the best AVG on LLaVA-OV and LLaVA-Video and ranks second to SEASON on Qwen2.5-VL ($68.66$ vs.\ $70.29$). Its largest gain is on MIX ($+6.22$ on Qwen2.5-VL), the only subset containing both positive and negative answers, so this gain is unlikely to come from a uniform shift toward rejecting events.

\textbf{Motion understanding.} On MotionBench (Table~\ref{tab:qwen_motion_categories}), the gains of \method{} concentrate on categories that center on the motion itself. Action order, camera motion, motion recognition, and repetition count improve by $1.81$, $2.82$, $2.87$, and $1.75$ points, raising their mean from $46.16$ to $48.47$, whereas the object- and location-centric categories change by less than $0.2$ points. \method{} is the best method on three of these four motion categories and second on action order. SEASON obtains the highest action-order score but loses $6.23$ points on camera motion and $6.97$ on motion recognition, lowering the overall average by $3.53$ points; \method{} improves the overall average from $53.80$ to $55.39$ without lowering any category. 

\textbf{General video understanding.} On Video-MME (Table~\ref{tab:qwen_motion_categories}), \method{} reaches
52.52\% against 52.33\% for the base model ($+0.19$), so its gains on
temporal benchmarks come without a loss in general video understanding
and with a slight improvement.

\subsection{Component analysis}
\label{sec:comanalys}

\begin{table}[t]
\centering
\caption{\textbf{Component ablation of \method{}} on
MotionBench and VideoHallucer.
AO: action order; CM: camera motion;
MR: motion recognition; ORH: object-relation
hallucination; TPH: temporal hallucination.}
\label{tab:ablation}
\footnotesize
\setlength{\tabcolsep}{4pt}
\renewcommand{\arraystretch}{1.12}
\resizebox{\columnwidth}{!}{%
\begin{tabular}{lcccccc}
\toprule
& \multicolumn{4}{c}{MotionBench}
& \multicolumn{2}{c}{VideoHallucer} \\
\cmidrule(lr){2-5}\cmidrule(lr){6-7}
Configuration
& AO & CM & MR & Avg$_3$
& ORH & TPH \\
\midrule
Qwen2.5-VL-7B
& 43.74 & 51.42 & 61.23 & 52.13
& 64.50 & 46.02 \\
\midrule
Foreground Occupancy
& 44.10 & 52.20 & 63.50 & 53.27
& 65.00 & 46.02 \\
Persistence-Guided Spatial
& 43.90 & 52.40 & 63.20 & 53.17
& 64.50 & 46.59 \\
\midrule
Spatial
& 43.95 & 52.40 & 63.20 & 53.18
& 65.00 & 46.02 \\
Temporal
& 44.30 & 53.40 & 63.40 & 53.70
& 64.00 & 46.59 \\
\midrule
\textbf{\method{}}
& \textbf{45.55}
& \textbf{54.24}
& \textbf{64.10}
& \textbf{54.63}
& \textbf{66.00}
& \textbf{47.73} \\
\bottomrule
\end{tabular}%
}

\end{table}

\begin{table}[t]
\centering
\caption{Evaluation of \method{} on the large-scale 32B model across the subtasks of EventHallusion and VideoHallucer.}
\label{tab:scale32b}
\setlength{\tabcolsep}{4pt}
\renewcommand{\arraystretch}{1.12}
\resizebox{\columnwidth}{!}{%
\begin{tabular}{lcccccc}
\toprule
Method & \multicolumn{3}{c}{EventHallusion} & \multicolumn{3}{c}{VideoHallucer} \\
\cmidrule(lr){2-4} \cmidrule(lr){5-7} 
 & ENTIRE & MISLEADING & MIX & ORH & SDH & TPH \\
\midrule
Qwen2.5-VL-32B~\cite{bai2025qwen25vl}      & 68.64 & 92.16 & 47.67 & 67.00 & 65.50 & 52.84 \\
+ \method{} & 71.92 & 93.14 & 54.92 & 69.00 & 72.50 & 55.11 \\
\bottomrule
\end{tabular}
}
\vspace{-12pt}
\end{table}

Table~\ref{tab:ablation} evaluates each component on Qwen2.5-VL-7B. Each spatial term alone raises the MotionBench average by $+1.04$ to $+1.14$ points, mainly through motion recognition, but changes ORH and TPH by at most $0.57$ points. The temporal residual alone gives a larger MotionBench gain ($+1.57$), most notably on camera motion ($51.42\%$ to $53.40\%$), but slightly lowers object-relation hallucination (ORH: $64.50\%$ to $64.00\%$). The full method is best on all six metrics, improving over the base model by $+2.50$ points on the MotionBench average-subset metric, $+1.50$ on ORH, and $+1.71$ on TPH. On action order, ORH, and TPH, the combined gain exceeds the sum of the individual gains; on ORH, for example, the spatial and temporal terms change accuracy by $+0.50$ and $-0.50$ points individually, but by $+1.50$ points when combined. This is consistent with complementary roles: the spatial term selects which tokens are emphasized, and the temporal residual adds how these tokens change between steps. In the appendix, the gains of \method{} persist at $16$ and $32$ frames on every subset except Misleading (Table~\ref{tab:frame_comparison}), and removing or randomizing the foreground guidance lowers accuracy below the base model on most tasks, whereas DINOv2-derived foreground weights still improve five of the six tasks (Table~\ref{tab:fg_estimator}).


\textbf{Scaling to 32B.} Applied to Qwen2.5-VL-32B without changing the method, \method{} improves all six subtasks (\cref{tab:scale32b}), by $+0.98$ to $+7.25$ points on EventHallusion and $+2.00$ to $+7.00$ points on VideoHallucer. The largest gains are on MIX ($47.67\%$ to $54.92\%$) and semantic-detail hallucination ($65.50\%$ to $72.50\%$), and the smallest is on MISLEADING, where the base model already reaches $92.16\%$. The gains therefore carry over to a larger model.

\textbf{Inference cost.}
Based on the macro-average inference latency on EventHallusion
(\cref{tab:latency_eventhallusion}), \method{} incurs a
$1.30\times$ latency relative to Qwen2.5-VL-7B and
$2.88\times$ relative to LLaVA-OV-7B, compared with
$1.50\times$/$2.18\times$ for TCD and
$2.32\times$/$5.73\times$ for SEASON, respectively.
The additional cost primarily arises from foreground mask
extraction using BiRefNet, which takes approximately
$0.228$ seconds per sample.
Unlike contrastive decoding methods, \method{} requires
only a single Video-LLM forward pass, with foreground
masks computed once per video.
The one-time BiRefNet loading overhead of $111.203$
seconds per job is excluded from per-sample latency.



\begin{figure}[t]
    \centering
    \includegraphics[width=1\linewidth]{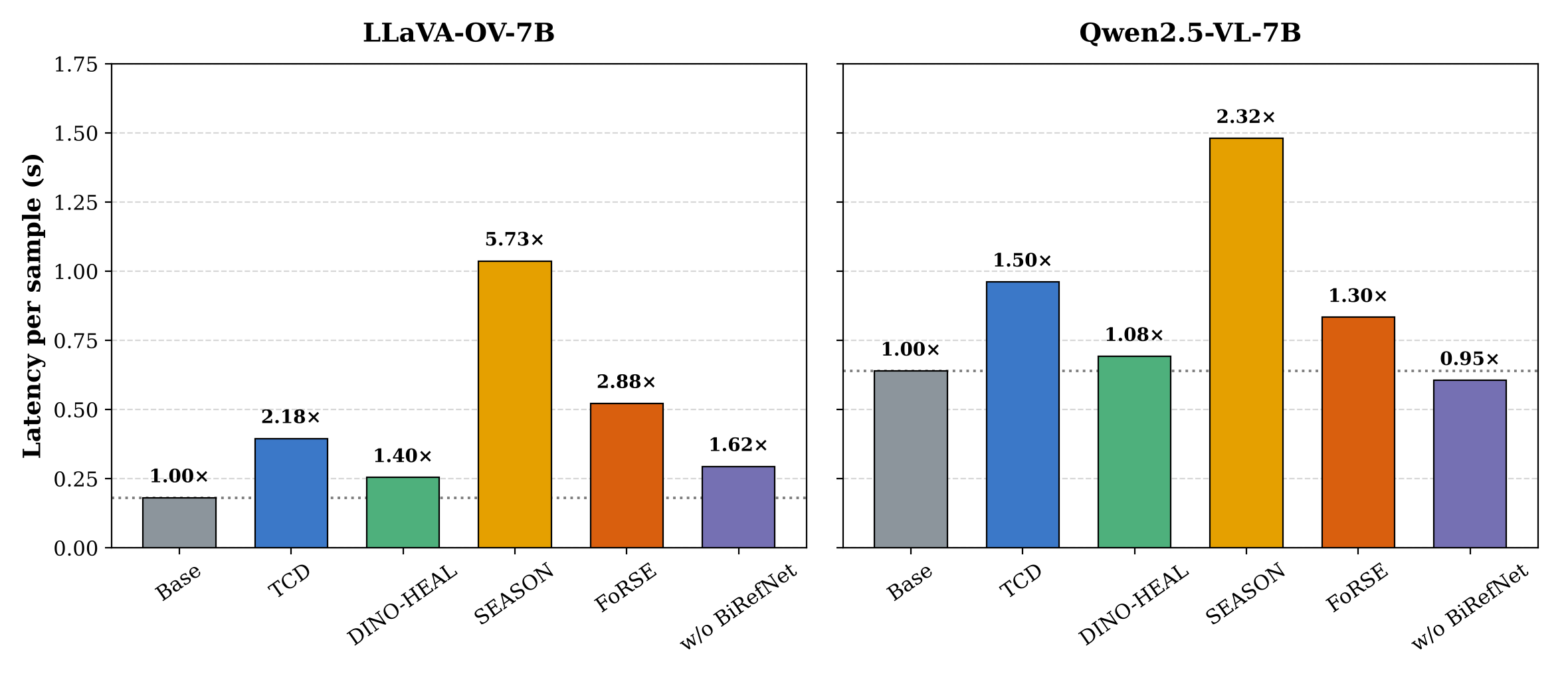}
    \caption{Inference latency on EventHallusion for two Video-LLM backbones (lower is better). Each bar is the macro-averaged time per sample. The label above each bar gives the latency relative to the unmodified backbone, which the dashed line marks.}
    \label{fig:latency}
    \vspace{-8pt}
\end{figure}

\section{Conclusion}\label{sec:conclu}

In this work, we examine temporal hallucinations in Video-LLMs through diagnostics of foreground attention and temporal sensitivity. Based on these observations, we propose \method{}, a training-free method that enhances visual tokens before they enter the frozen language model. \method{} combines foreground weighting, spatial persistence, and foreground-gated inter-frame residuals to emphasize relevant regions and their changes over time. It improves performance across all six backbone-benchmark combinations on VideoHallucer and EventHallusion, with gains of up to 4.38 and 4.59 percentage points, respectively.

\textbf{Limitations and future work.} \method{} uses an
off-the-shelf foreground estimator, so its benefit depends on mask
quality and on the frames that are sampled. The residual compares tokens
at fixed positions, which keeps the method tracking-free and
backbone-agnostic. It also responds to camera motion, which shifts the
foreground across the token grid, consistent with the gain on camera
motion (\cref{tab:qwen_motion_categories}). Motion-aligned
correspondence and adaptive frame sampling could extend it to larger
displacements. Finally, our diagnostics motivate the design through
correlational evidence; causal interventions are a natural next step to
connect the diagnosed failures and the gains more directly.
\clearpage

\section*{LLM Usage Statement}
We used general-purpose LLM assistants (ChatGPT and Claude) for routine
support: assistance with writing and debugging code, searching and
summarizing related literature, and editing the text for grammar and
clarity. All code was reviewed, tested, and run by the authors; all cited
works were checked by the authors; and all reported results come from
our own experiments. The method, experimental design, results, and
conclusions are the authors' own, and the authors take full
responsibility for the content of this paper.

{
    \small
    \bibliographystyle{ieeenat_fullname}
    \bibliography{main}
}

\clearpage
\setcounter{page}{1}
\maketitlesupplementary
\raggedbottom



\section{Implementation and Evaluation Details}
\label{sec:rationale}
\providecommand{\NEW}[1]{\textbf{[#1]}}

\subsection{Implementation Details}
\label{sec:Implementation}

\paragraph{Shared inference protocol.}
Within each experiment, all methods, including the unmodified backbone
(Base), use the same backbone checkpoint, prompt, answer
parser, and decoding configuration. Each video is decoded in full with
OpenCV, and frames are selected at the nearest-integer indices of an
equally spaced grid between the first and last decodable frames; videos
with fewer frames than requested repeat indices so that the input length
stays fixed. Sampling is deterministic for a given frame budget; each run
recomputes the indices and records them in a per-run
frame manifest. Decoding is greedy, without sampling and with a single
beam; the configured temperature of 0 therefore has no effect. The
processor uses its default image-resolution policy without explicit pixel
bounds. Inference runs one sample per batch with seed 42, and no method
updates model parameters. The number of frames and the generation limit
depend on the benchmark (\cref{tab:unified_protocol}).

\begin{table}[h]
\centering
\caption{Frames per video and maximum number of new tokens for selected experiments and runs. Other settings follow \cref{sec:Implementation}.}
\label{tab:unified_protocol}
\setlength{\tabcolsep}{4pt}
\resizebox{\columnwidth}{!}{
\begin{tabular}{lcc}
\toprule
Experiment & Frames & Max.\ new tokens \\
\midrule
VideoHallucer, EventHallusion & 8 & 128 \\ 
MotionBench (16-frame runs)   & 16 & 16 \\
Video-MME                     & 8 & 16 \\
Latency (\cref{sec:supp_latency}) & 8 & 128 \\
Frame-count study (\cref{tab:frame_comparison}) & 8 / 16 / 32 & 128 \\ 
TempCompass diagnostics (\cref{app:probe}) & 32 & -- \\
\bottomrule
\end{tabular}%
} 
\end{table}

\paragraph{\method{}.}
\method{} is applied to the projected visual tokens
$V\in\mathbb{R}^{T\times P\times D}$ after each backbone's spatial pooling
and temporal merging, immediately before they enter the language model;
$T$ counts temporal steps after merging, as in \cref{sec:supp_diag}. The
enhanced tokens $V'$ replace $V$ at the same sequence positions; text and
special visual tokens are left unchanged.
BiRefNet~\citep{zheng2024birefnet} processes frames at $1024\times1024$
with ImageNet normalization, in batches of eight. BiRefNet's foreground predictions are binarized to obtain a foreground mask for each frame. Each mask is resized to the visual encoder's input resolution and averaged over the pixels covered by each visual token to obtain the foreground occupancy $F$ in \cref{sec:fg}. For backbones with temporal merging, we also average the foreground occupancies over the frames merged into each temporal step. The temporal residual (\cref{eq:temporal}) uses $d_{1,p}=0$ and $\epsilon=10^{-6}$.

\paragraph{Baselines.}
TCD and DINO-HEAL are adapted from their public codebases. SEASON had no
public implementation at the time of our experiments; we reimplemented it
from the published description, so its results are a best-effort
reproduction. The settings below describe the Qwen2.5-VL-7B configuration.
\begin{itemize}
\item \textbf{TCD}~\citep{zhang2024eventhallusion} builds a negative view
from four uniformly selected input frames and contrasts its next-token
logits with those of the original view. The plausibility constraint is
applied in raw-logit space; if it masks every token, the argmax of the
original branch is used.
\item \textbf{DINO-HEAL}~\citep{li2025vidhalluc} computes saliency with
DINOv2-Large~\citep{dinov2} and reweights the visual features with
weights 0.3 (features) and 0.7 (saliency).
\item \textbf{SEASON}~\citep{wu2026season} combines a temporally
homogenized negative and a spatially perturbed negative (Gaussian noise,
standard deviation 0.1), with self-diagnostic weights computed from the
attention of decoder layers 20-23 for Qwen2.5-VL-7B
(layers 60--63 for Qwen2.5-VL-32B).
\end{itemize}

\paragraph{Evaluation metrics.}
For VideoHallucer~\citep{wang24videohallucer}, a question pair counts as correct only if both the basic and the hallucinated question are answered correctly. For EventHallusion~\citep{zhang2024eventhallusion}, we report question accuracy with the official splits and answer parser. For MotionBench~\citep{hong2025motionbench} and Video-MME~\citep{fu2025videomme}, we report multiple-choice accuracy; MotionBench is also broken down into its six categories (AO, CM, LM, MR, MO, RC). Runtime errors and invalid answers are logged separately, kept in the denominator, and counted as incorrect.

\paragraph{Reproducibility.}
For each prediction, the harness logs the checkpoint, configuration, sampled frame indices, method parameters, generation settings, raw response, parsed answer, and parser status. Resumed runs reuse a sample only if its inference finished without error and its answer was parsed successfully.
\subsection{Hyperparameter Selection}
\label{app:hparam}

\paragraph{Protocol.}
\method{} has three coefficients: the foreground gain $\alpha$, the persistence gain $\alpha_s$, and the residual weight $\beta$. We select them on a development subset of VidHalluc~\citep{li2025vidhalluc} with 100 TSH videos and 50 MCQ videos. VidHalluc is not used for evaluation, so no evaluation benchmark is involved in this choice. We search $\alpha\in\{0.2,0.4,0.6,0.8\}$, $\alpha_s\in\{0.1,0.2,0.4,0.8\}$, and $\beta\in\{0.1,0.2,0.4,0.6,0.8\}$ on Qwen2.5-VL-7B, score each setting by the mean of TSH and MCQ accuracy, and keep the selected setting fixed for all evaluation benchmarks.

\begin{figure*}[t]
\centering
\includegraphics[width=0.8\textwidth]{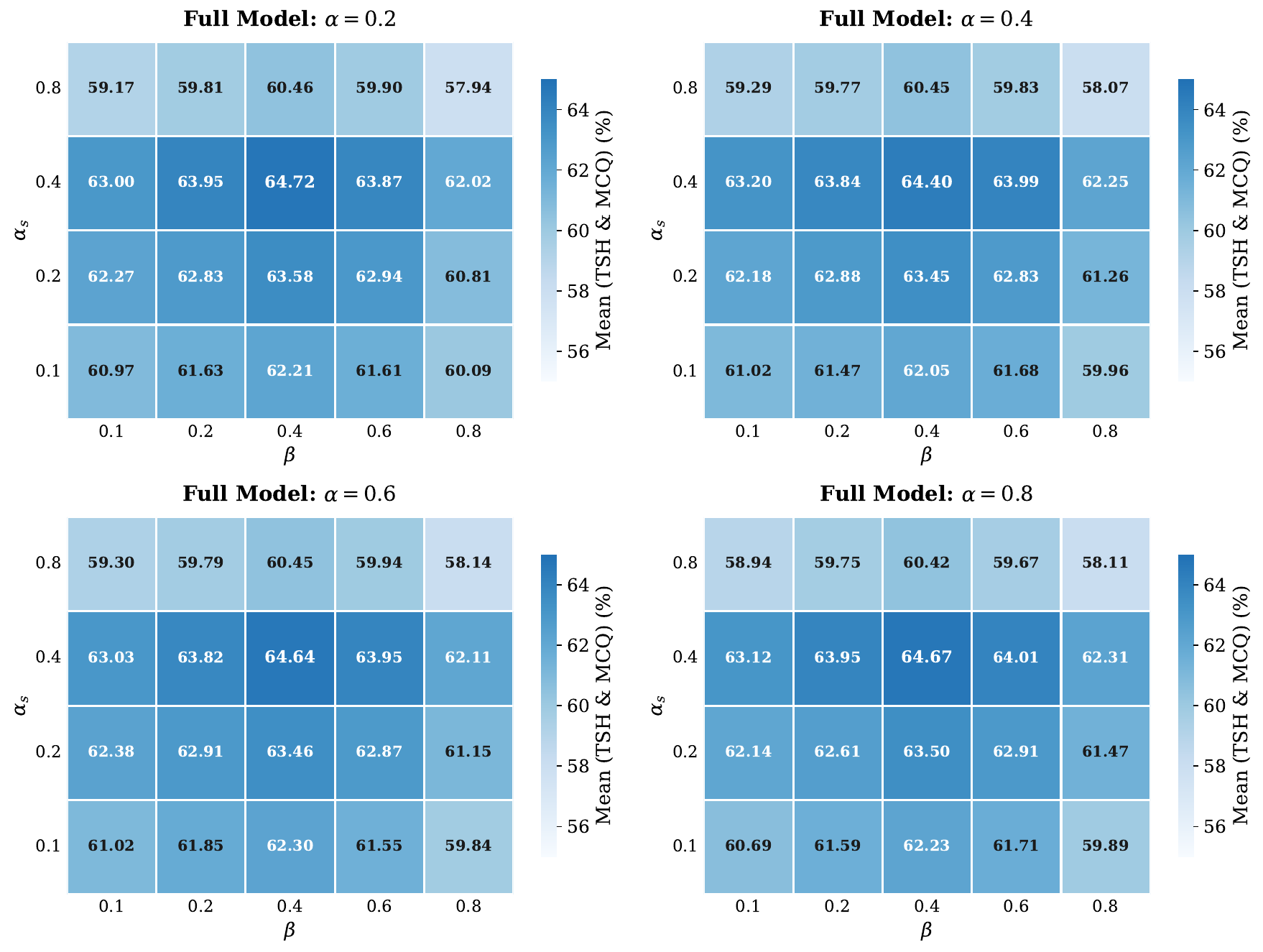}
\caption{\textbf{Hyperparameter selection on held-out data}
(Qwen2.5-VL-7B). Mean of TSH and MCQ accuracy (\%) on a development subset
of VidHalluc~\citep{li2025vidhalluc} (100 TSH and 50 MCQ videos), which is
disjoint from all evaluation benchmarks. Each panel fixes $\alpha$; rows
vary $\alpha_s$ and columns vary $\beta$. All panels peak at
$\alpha_s=\beta=0.4$.}
\label{fig:hparam_dev}
\end{figure*}

\paragraph{Results.}
\Cref{fig:hparam_dev} shows the full grid. In every panel, the mean accuracy peaks at $\alpha_s=\beta=0.4$, and each row and column of the grid also peaks at $0.4$. Larger values of either coefficient reduce the accuracy: at $\alpha_s=0.8$, the mean falls to $57.94$--$60.46\%$, and at $\beta=0.8$ to $57.94$--$62.31\%$, which suggests that an overly strong persistence term or residual distorts the visual tokens. Within the tested range, $\alpha$ has little effect: at $\alpha_s=\beta=0.4$, the mean is $64.72$, $64.40$, $64.64$, and $64.67\%$ for $\alpha=0.2$, $0.4$, $0.6$, and $0.8$. The method is also not sensitive to the exact setting: for $\alpha_s\in\{0.2,0.4\}$ and $\beta\in\{0.2,0.4,0.6\}$, every setting reaches at least $62.61\%$, within $2.11$ points of the best one. Because $\alpha$ changes the best score by at most $0.32$ points, we fix $\alpha=0.4$ and use $(\alpha,\alpha_s,\beta)=(0.4,0.4,0.4)$ for all benchmarks.

\section{Diagnostic Protocols}\label{sec:supp_diag}

\subsection{Notation}
For a video with $T$ temporal steps (after backbone-specific merging) and $P$ visual tokens per step, $V\in\mathbb{R}^{T\times P\times D}$ denotes the projected visual tokens and $F\in[0,1]^{T\times P}$ the foreground occupancy of \cref{sec:fg}. We call token $(t,p)$ a foreground token if $F_{t,p}\ge\tau_{\mathrm{fg}}$ and a background token if $F_{t,p}\le\tau_{\mathrm{bg}}$, and write
\begin{equation}
\mathcal{F}_t=\{p : F_{t,p}\ge\tau_{\mathrm{fg}}\},\qquad
\mathcal{B}_t=\{p : F_{t,p}\le\tau_{\mathrm{bg}}\}.
\end{equation}
Tokens with $\tau_{\mathrm{bg}}<F_{t,p}<\tau_{\mathrm{fg}}$ are partially occupied and excluded from both sets. We use $\tau_{\mathrm{fg}}=0.5$ and $\tau_{\mathrm{bg}}=0.05$. 

\subsection{Foreground attention metrics (F1)}\label{sec:supp_f1}

\paragraph{Answer-to-visual attention.}
Given a video and a question, we run one prefill forward pass and take the attention from the last prompt token, which predicts the first answer token, to every visual token. Let $\alpha^{(\ell,h)}_{t,p}$ be this attention weight at layer $\ell$ and head $h$. We average over the $H$ heads and over a set of layers $\mathcal{L}$:
\begin{equation}
a_{t,p}=\frac{1}{|\mathcal{L}|\,H}\sum_{\ell\in\mathcal{L}}\sum_{h=1}^{H}\alpha^{(\ell,h)}_{t,p}.
\end{equation}
Unless stated otherwise, $\mathcal{L}$ contains the last decoder layer.
The weights $a_{t,p}$ are not renormalized over visual tokens, so they also reflect how much attention the answer position assigns to the video as a whole.



\subsection{Attention visualization (F2)}\label{sec:supp_f2}
\Cref{fig:diag} shows $a_{t,p}$ from the last decoder layer of Qwen2.5-VL-7B on VideoHallucer. For each step, the $P$ weights are reshaped to the $h\times w$ token grid, min--max normalized within the video, upsampled to frame resolution with bilinear interpolation, and overlaid on the first frame of that step. The visualization is qualitative and is not used to compute any reported number.
\subsection{Probing protocol (F3)}
\label{app:probe}

\paragraph{Data and splits.}
We use the direction questions of TempCompass~\cite{liu2024tempcompass} with 32 uniformly sampled frames per video; after the temporal merging of Qwen2.5-VL, each clip has $T=16$ steps. Each clip $x$ is paired with its time-reversed version $\bar{x}$, which receives the opposite direction label, so the label distribution is balanced and chance accuracy is 50\%. Questions are split by source video into training and test sets, and $x$ and $\bar{x}$ are always in the same split. On the horizontal axis, the 136 questions are split into 80 training and 56 test questions (160 and 112 samples including reversed clips) from 7 held-out source videos. The vertical, depth, and rotation axes follow the same protocol; their numbers of held-out sources and questions are listed in Table~\ref{tab:diag_f3}a.

\paragraph{Representations.}
Both probes read hidden states inside the language model. Let $h^{(\ell)}_{t,p}$ be the hidden state at layer $\ell$ of the visual token $(t,p)$, and let $M_{t,p}\in[0,1]$ be the BiRefNet object mask pooled onto the token grid. We pool the object tokens of each step and average the differences between adjacent steps:
\begin{equation}
r^{(\ell)}_t = \frac{\sum_p M_{t,p}\, h^{(\ell)}_{t,p}}{\sum_p M_{t,p} + \epsilon},
\qquad
D^{(\ell)} = \frac{1}{|\mathcal{V}|}\sum_{t\in\mathcal{V}} \big(r^{(\ell)}_{t+1}-r^{(\ell)}_{t}\big),
\label{eq:probe_d}
\end{equation}
where $\mathcal{V}$ is the set of adjacent step pairs in which the object is present at both steps. $D$ thus summarizes how the object representation changes between steps. The decision state $Z^{(\ell)}\in\mathbb{R}^{D_{\mathrm{LLM}}}$ is the hidden state at layer $\ell$ of the last prompt token, \ie, the position from which the first answer token is predicted.

\paragraph{Probes.}
Each probe is an L2-regularized logistic regression on standardized inputs, with mean and variance computed on the training split only. The regularization strength and the layer $\ell$ of each probe are selected by grouped 5-fold cross-validation on the training videos, with groups defined by source video. For the flip rates of \cref{tab:diag_f3}a, the selected layers of $Z$ are 5, 14, 20, and 26 for the horizontal, vertical, depth, and rotation axes. For the direction accuracy of \cref{tab:diag_f3}b, $Z$ is fixed to the final layer (layer 28). The probe is then refitted on the full training split and evaluated once on the test split. Because the two panels use different layers of $Z$, their $Z$ columns are not directly comparable.

\paragraph{Layer of $Z$.}
\Cref{sec:temporal_probe} describes $Z$ at the final layer, from which the answer is produced; this is the layer used for the direction accuracy in \cref{tab:diag_f3}b. For the flip rates in \cref{tab:diag_f3}a, we report $Z$ at its best layer selected by grouped cross-validation, which gives the decision state the most favorable chance to respond to reversal. 
Even at these layers, $Z$ flips on at most 12.5\% of reversals. The visual-difference probe $D$ flips on 80.0\% and 75.0\% of reversals on the depth and rotation axes and on 50.0\% on the horizontal and vertical axes. These are the flip rates that Sec.~4 refers to when it states that the visual representations respond to temporal order.

\paragraph{Reversal flip rate.}
For a predictor $g$ (the probe on $D$, the probe on $Z$, or the Video-LLM's answer), the set of held-out source videos $\mathcal{S}$, and the original test clips $\mathcal{D}_s$ of source $s$,
\begin{equation}
\mathrm{Flip}(g) = \frac{1}{|\mathcal{S}|}\sum_{s\in\mathcal{S}} \frac{1}{|\mathcal{D}_s|}\sum_{x\in\mathcal{D}_s} \mathbb{1}\big[g(x)\neq g(\bar{x})\big].
\end{equation}
Because reversal also reverses the correct answer, a predictor that is always correct has $\mathrm{Flip}=100\%$, and a predictor whose output does not depend on the clip has $\mathrm{Flip}=0\%$. The flip rate therefore measures how much a predictor responds to reversal, not whether its answers are correct.

\paragraph{Input controls.}
We evaluate two perturbed versions of each clip. \emph{Shuffled}: the sampled frames are randomly permuted with a fixed seed, which preserves appearance and destroys temporal order. \emph{Static}: a single frame is repeated at every position, which removes all motion. For each condition, the probes are refitted on the perturbed training clips and evaluated on the perturbed test clips, with the labels of the original clips and the same source-disjoint split. A probe that relies on temporal order should then fall to chance. The below-chance accuracy of the $D$ probe under shuffling (28.6\%) reflects the small number of held-out sources and is not interpreted further.


\begin{table}[t]
\centering
\caption{\textbf{Temporal diagnostics with \method{} on TempCompass.}
The protocol of \cref{tab:diag_f3} is repeated with \method{} enabled
(``+\,\method{}'' rows); the other rows repeat \cref{tab:diag_f3}. Results
are macro-averaged over source videos. \#Src and \#Q denote held-out
source videos and questions. (a) Reversal flip rate measures temporal
sensitivity, not prediction correctness. (b) Horizontal direction
accuracy. $D$ and $Z$ denote visual-difference and decision-state probes,
respectively. As in Tab. 2, probe layers are selected by cross-validation in (a), and $Z$ uses the final layer in (b). }
\label{tab:diag_f3_\method{}}
\small
\setlength{\tabcolsep}{4pt}
\begin{tabular}{lccccc}
\toprule
 & \#Src & \#Q & $D$ & $Z$ & Video-LLM \\
\midrule
\multicolumn{6}{l}{\textit{(a) Reversal flip rate (\%)}} \\
Horizontal & 7 & 56 & 50.0 & 10.7 & 15.0 \\
\quad + \method{} & & & 56.4 & 15.7 & 18.2 \\
Vertical   & 4 & 19 & 50.0 & 12.5 & 31.3 \\
\quad + \method{} & & & 55.0 & 16.7 & 37.5 \\
Depth      & 5 & 40 & 80.0 &  4.0 & 22.7 \\
\quad + \method{} & & & 85.0 &  9.0 & 26.7 \\
Rotation   & 4 & 28 & 75.0 & 12.5 &  6.3 \\
\quad + \method{} & & & 81.3 & 16.7 &  9.4 \\
\midrule
\multicolumn{6}{l}{\textit{(b) Horizontal direction accuracy (\%)}} \\
Original   & 7 & 56 & 51.4 & 59.3 & 50.0 \\
\quad + \method{} & & & 56.4 & 63.1 & 53.2 \\
\bottomrule
\end{tabular}
\end{table}

\subsection{Temporal Diagnostics with \method{}}
\label{sec:diag_\method{}}
We repeat the probing protocol of \cref{sec:temporal_probe} with \method{} enabled (\cref{tab:diag_f3_\method{}}). On all four direction axes, the reversal flip rates increase, by $5.0$-$6.4$ points for $D$, $4.2$-$5.0$ points for $Z$, and $3.1$-$6.2$ points for the model's answers, so the enhanced representations and answers respond more to temporal order. On horizontal questions, direction accuracy rises from $51.4\%$ to $56.4\%$ for $D$, from $59.3\%$ to $63.1\%$ for $Z$, and from $50.0\%$ to $53.2\%$ for the model. These changes are consistent across axes but small, and they are measured on few held-out sources; the decision state still flips on fewer than one in five reversals.

\section{Additional Results}
\label{sec:supp_results}

\subsection{Latency Report}
\label{sec:supp_latency}
\providecommand{\NEW}[1]{\textbf{[#1]}}

\paragraph{Setup.}
All latencies are measured on a single NVIDIA H200 GPU under the
inference protocol of \cref{sec:Implementation}: eight frames per video,
batch size one, the same backbone checkpoint, and greedy decoding with at
most 128 new tokens for every method. DINO-HEAL computes its saliency on
the GPU in these runs. Timing starts after the frames have been sampled and
stops when generation ends, so it covers model inference and the
mitigation method but not video decoding or disk I/O. The first five
questions of each run serve as warm-up and are excluded. We report per-question latency on the
\emph{Entire}, \emph{Misleading}, and \emph{Mix} subsets of
EventHallusion~\citep{zhang2024eventhallusion}, together with two
averages:
\begin{align}
L_{\mathrm{macro}} &= \tfrac{1}{3}\left(L_E+L_M+L_X\right),\\
L_{\mathrm{weighted}} &= \frac{N_E L_E+N_M L_M+N_X L_X}{N_E+N_M+N_X},
\label{eq:latency_avg}
\end{align}
where $L_E$, $L_M$, $L_X$ are the mean per-question latencies and $N_E$,
$N_M$, $N_X$ the numbers of questions that completed without error
($114$, $102$, and $193$).  \Cref{fig:latency} and the ratios below use $L_{\mathrm{macro}}$;
\cref{tab:latency_eventhallusion} lists both.

\paragraph{Comparison.}
Relative to the unmodified backbone, \method{} increases the macro-averaged latency by $1.30\times$ on Qwen2.5-VL-7B and $2.88\times$ on LLaVA-OV-7B. TCD costs $1.50\times$ and $2.18\times$, and SEASON $2.32\times$ and $5.73\times$ (\cref{fig:latency}). On LLaVA-Video-7B, \method{} takes 0.993\,s per sample, against 1.292\,s for SEASON. Mask extraction with BiRefNet takes 0.228\,s per sample on average. On LLaVA-OV-7B, whose Base model is the fastest, it accounts for about two thirds of the 0.341\,s overhead of FoRSE. Unlike contrastive decoding methods, \method{} adds no decoding branch: it requires a single Video-LLM forward pass, and the masks are computed once per video.

\begin{table*}[h!]
\centering
\caption{
Per-sample inference latency (seconds/sample) on EventHallusion~\citep{zhang2024eventhallusion} under the unified 8-frame evaluation protocol.
Macro Avg.\ assigns equal weight to the three subsets, whereas Weighted Avg.\ accounts for the number of evaluated samples in each subset.
BiRefNet introduces a one-time loading overhead of 111.203 seconds per job, while foreground-mask extraction averages 0.228 seconds per sample. Within each backbone, bold marks the lowest and underline the second-lowest latency per column. Lower is better.}
\label{tab:latency_eventhallusion}

\setlength{\tabcolsep}{5pt}

\begin{tabular}{lrrrrr}
\toprule
Model / Method
& ENTIRE
& MISLEADING
& MIX
& Macro Avg.
& Weighted Avg. \\
\midrule

LLaVA-OV-7B
& \textbf{0.224}
& \textbf{0.157}
& \textbf{0.163}
& \textbf{0.181}
& \textbf{0.180} \\
+TCD
& 0.407 & 0.367 & 0.412 & 0.395 & 0.398 \\
+DINO-HEAL
& \underline{0.255}
& \underline{0.247}
& \underline{0.259}
& \underline{0.254}
& \underline{0.254} \\
+SEASON
& 0.988 & 1.081 & 1.043 & 1.037 & 1.037 \\
\method{}
& 0.520 & 0.514 & 0.533 & 0.522 & 0.524 \\

\midrule

Qwen2.5-VL-7B
& \textbf{0.635}
& \textbf{0.633}
& \textbf{0.650}
& \textbf{0.639}
& \textbf{0.641} \\
+TCD
& 0.960 & 0.946 & 0.977 & 0.961 & 0.963 \\
+DINO-HEAL
& \underline{0.683} & \underline{0.683} & \underline{0.710} & \underline{0.692} & \underline{0.694} \\
+SEASON
& 1.566 & 1.097 & 1.776 & 1.480 & 1.548 \\
\method{}
& 0.811 & 0.848 & 0.840 & 0.833 & 0.833 \\

\midrule

LLaVA-Video-7B
& \textbf{0.297}
& \textbf{0.267}
& \textbf{0.307}
& \textbf{0.290}
& \textbf{0.293} \\
+TCD
& 0.418 & 0.454 & 0.449 & 0.440 & 0.441 \\
+DINO-HEAL
& \underline{0.410}
& \underline{0.363}
& \underline{0.373}
& \underline{0.382}
& \underline{0.382} \\
+SEASON
& 1.256 & 1.296 & 1.325 & 1.292 & 1.296 \\
\method{}
& 1.011 & 0.985 & 0.984 & 0.993 & 0.993 \\

\bottomrule
\end{tabular}
\end{table*}


\begin{table}[t]
\centering
\caption{\textbf{Residual controls} on Qwen2.5-VL-7B. Random and Shuffled
keep the spatial term, norm matching, and foreground gating of \method{}
and replace only the residual: shuffled residuals use temporally permuted
steps, and random residuals use Gaussian vectors of the same norm. The
other rows repeat \cref{tab:ablation}.}
\label{tab:residual_controls}
\resizebox{\columnwidth}{!}{%
\begin{tabular}{lcccccc}
\toprule
& \multicolumn{4}{c}{MotionBench} & \multicolumn{2}{c}{VideoHallucer} \\
\cmidrule(lr){2-5}\cmidrule(lr){6-7}
Residual & AO & CM & MR & Avg$_3$ & ORH & TPH \\
\midrule
Qwen2.5-VL-7B          & 43.74 & 51.42 & 61.23 & 52.13 & 64.50 & 46.02 \\
Spatial  & 43.95 & 52.40 & 63.20 & 53.18 & 65.00 & 46.02 \\
Random              & 43.55 & 51.69 & 62.58 & 52.61 & 64.50 & 45.45 \\
Shuffled            & 44.12 & 52.99 & 63.40 & 53.50 & 65.00 & 46.59 \\
\midrule
\method{}           & \textbf{45.55} & \textbf{54.24} & \textbf{64.10} & \textbf{54.63} & \textbf{66.00} & \textbf{47.73} \\
\bottomrule
\end{tabular}}
\end{table}

\subsection{Residual controls} 
\label{app:residual_controls}

To test whether the gain comes from temporal change rather than from perturbing foreground tokens, we keep the spatial term, norm matching, and foreground gating fixed and replace only the residual (\cref{tab:residual_controls}). Random residuals of the same norm lower the MotionBench average below the spatial row ($52.61$ vs.\ $53.18$), so adding arbitrary vectors to foreground tokens does not help. Shuffled residuals, which keep the frame content but break the temporal order, recover little of the gain ($53.50$). Only the order-preserving residual of \method{} yields a clear improvement ($54.63$ on MotionBench, $66.00$ on ORH, and $47.73$ on TPH), which indicates that the gain depends on inter-frame change in the correct order.

\subsection{Effect of Frame Count}
\label{app:frame_count}

Table~\ref{tab:frame_comparison} compares \method{} with the base model using 8, 16, and 32 input frames.  \method{} improves all five metrics at $8$ frames and four of the five metrics at both $16$ and $32$ frames. On VideoHallucer, it consistently improves ORH and TPH across all three frame budgets. On EventHallusion, it improves Entire and Mix throughout, but reduces Misleading accuracy by $0.98$ and $1.97$ percentage points at 16 and 32 frames, respectively. Increasing the frame count alone does not consistently improve accuracy: for example, the base model's TPH score drops from 46.02\% at 8 frames to 42.05\% at 16 frames. These results indicate that \method{} remains beneficial across different frame budgets, although its gains vary by subset.

\begin{table}[t]
\centering
\caption{
Performance (\%) with different numbers of input frames.
EventHallusion~\citep{zhang2024eventhallusion} reports question accuracy;
VideoHallucer~\citep{wang24videohallucer} reports pair accuracy.
Bold indicates the better result within each frame configuration.
}
\label{tab:frame_comparison}

\setlength{\tabcolsep}{2.2pt}
\renewcommand{\arraystretch}{1.08}

\begin{tabular}{clccccc}
\toprule
\multirow{2}{*}{Frames}
& \multirow{2}{*}{Method}
& \multicolumn{3}{c}{EventHallusion}
& \multicolumn{2}{c}{VideoHallucer} \\
\cmidrule(lr){3-5}
\cmidrule(lr){6-7}
& & Entire & Misleading & Mix & ORH & TPH \\
\midrule

\multirow{2}{*}{8}
& Base
& 64.04 & 87.25 & 40.93 & 64.50 & 46.02 \\
& \method{}
& \textbf{66.67}
& \textbf{92.16}
& \textbf{47.15}
& \textbf{66.00}
& \textbf{47.73} \\

\midrule

\multirow{2}{*}{16}
& Base
& 65.79
& \textbf{92.16}
& 46.63
& 64.00
& 42.05 \\
& \method{}
& \textbf{66.67}
& 91.18
& \textbf{48.70}
& \textbf{66.00}
& \textbf{43.75} \\

\midrule

\multirow{2}{*}{32}
& Base
& 61.95
& \textbf{89.22}
& 47.15
& 66.00
& 45.45 \\
& \method{}
& \textbf{65.49}
& 87.25
& \textbf{47.67}
& \textbf{68.00}
& \textbf{46.02} \\

\bottomrule
\end{tabular}
\end{table}



\subsection{Effect of Foreground Guidance}
\label{app:fg_estimator}

\Cref{tab:fg_estimator} keeps the coefficients of \method{} fixed and changes only the occupancy $F$. \emph{No FG} sets $F_{t,p}=1$ for every token, so the enhancement is applied uniformly over the frame. \emph{Random FG} draws $F$ [from $\mathcal{U}(0,1)$ per token, seed 42]. \emph{DINOv2 FG} derives $F$ from DINOv2-Large~\citep{dinov2} saliency and pools it onto the token grid in the same way as the BiRefNet masks.

\paragraph{Uninformative guidance hurts.}
Without foreground guidance, accuracy falls below the Base model on five of the six tasks; only camera motion improves ($+1.31$). With random weights, accuracy falls below the Base model on all six tasks, by up to $4.50$ points on ORH. Averaged over AO, CM, and MR, the Base model reaches 52.13\%, No FG 51.65\%, and Random FG 49.08\%; averaged over ORH, TPH, and SDH, the values are 57.84\%, 57.15\%, and 54.39\%. The gain therefore depends on where the enhancement is applied, not on perturbing the visual tokens as such.

\paragraph{Comparison of foreground estimators.}
With DINOv2-derived weights, \method{} improves over the Base model on five
tasks and matches it on MR, reaching 53.50\% on the MotionBench
categories and 60.89\% on VideoHallucer, against 54.63\% and 61.74\% with
BiRefNet. The two estimators tie on CM, and the largest gaps are on MR
($2.87$ points) and SDH ($1.50$ points). Both estimators give gains, and the sharper object-level masks of BiRefNet help most on MR and SDH, where the answer depends on a specific object.

\begin{table}[t]
\centering
\caption{\textbf{Foreground guidance ablation}
on Qwen2.5-VL-7B~\citep{bai2025qwen25vl}, evaluated on
MotionBench~\citep{hong2025motionbench} and
VideoHallucer~\citep{wang24videohallucer}.
No FG removes foreground guidance, Random FG uses random
foreground weights, and \method{} (DINOv2 FG) replaces
BiRefNet~\citep{zheng2024birefnet} foreground weights with those from
DINOv2~\citep{dinov2}. Full \method{} uses BiRefNet.
All values are accuracy (\%).
Bold indicates the highest score in each column, including ties.}
\label{tab:fg_estimator}
\scriptsize
\setlength{\tabcolsep}{3pt}
\resizebox{\columnwidth}{!}{%
\begin{tabular}{@{}lrrrrrr@{}}
\toprule
& \multicolumn{3}{c}{\textbf{MotionBench}}
& \multicolumn{3}{c}{\textbf{VideoHallucer}} \\
\cmidrule(lr){2-4}
\cmidrule(lr){5-7}
\textbf{Configuration}
& \textbf{AO}
& \textbf{CM}
& \textbf{MR}
& \textbf{ORH}
& \textbf{TPH}
& \textbf{SDH} \\
\midrule
Base
& 43.74 & 51.42 & 61.23
& 64.50 & 46.02 & 63.00 \\
No FG
& 43.35 & 52.73 & 58.86
& 64.00 & 45.45 & 62.00 \\
Random FG
& 41.62 & 48.05 & 57.58
& 60.00 & 43.18 & 60.00 \\
\method{} (DINOv2 FG)
& 45.03 & \textbf{54.24} & 61.23
& 65.50 & 47.16 & 70.00 \\
\textbf{\method{}}
& \textbf{45.55} & \textbf{54.24} & \textbf{64.10}
& \textbf{66.00} & \textbf{47.73} & \textbf{71.50} \\
\bottomrule
\end{tabular}
}
\end{table}

\subsection{Additional Qualitative Evaluation}
\label{app:qualitative}

\Cref{fig:qual_1,fig:qual_2,fig:qual_3,fig:qual_4,fig:qual_5} show five questions that Qwen2.5-VL-7B answers incorrectly and \method{} answers correctly. Each column is one temporal step and shows its first sampled frame (frames 0, 2, 4, and 6). The rows show the frame, the Base attention, the relative feature change $\lVert V'-V\rVert/\lVert V\rVert$ with the foreground contour in white, and the attention after \method{}. The two attention rows share one color scale per example.

\paragraph{Spatial changes and attention.}
In \cref{fig:qual_1}, feature changes are visible around the speaker and
the passengers, while the Base and enhanced attention maps retain several
background responses. In \cref{fig:qual_2}, the highlighted regions include
a railing in the first column and the person setting the board upright in the last;
the intermediate columns show less localized changes. In
\cref{fig:qual_3}, feature changes appear around the person and the hand
holding scissors, with attention changes also visible near those regions.
\Cref{fig:qual_4} includes a black first frame and later highlights several
people, whereas \cref{fig:qual_5} highlights regions around the fire and
the hand-held object. Attention remains distributed across foreground and
background in several panels, so the visualizations do not show a uniform
shift to the foreground.

\paragraph{Interpretation and limitations.}
The examples show where features and attention differ for selected inputs;
they do not establish that the visualized changes caused the answer change.
The images are labeled wrong-to-correct, so they are not a representative
sample of all outcomes. A quantitative analysis and examples where the
method changes a correct answer to an incorrect one would be needed to
characterize reliability and failure modes.

\newcommand{\qualpair}[8]{%
\begin{figure*}[p]
\centering
\includegraphics[width=0.75\textwidth]{sec/figures/Enhance/#1}
\caption{\textbf{#2} #3}
\label{#4}
\vspace{6mm}
\includegraphics[width=0.75\textwidth]{sec/figures/Enhance/#5}
\caption{\textbf{#6} #7}
\label{#8}
\end{figure*}}

\newcommand{\qualfig}[4]{%
\begin{figure*}[p]
\centering
\includegraphics[width=0.75\textwidth]{sec/figures/Enhance/#1}
\caption{\textbf{#2} #3}
\label{#4}
\end{figure*}}

\qualpair
{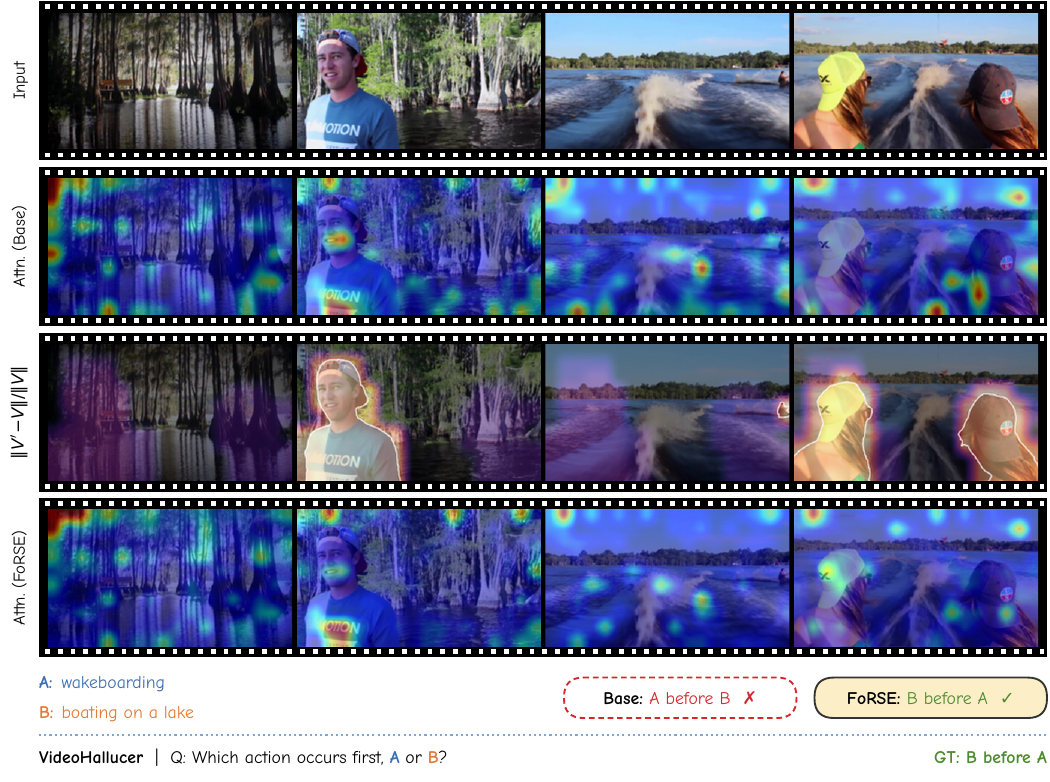}{Example 1.}
{The feature change concentrates on the speaker and the passengers.}{fig:qual_1}
{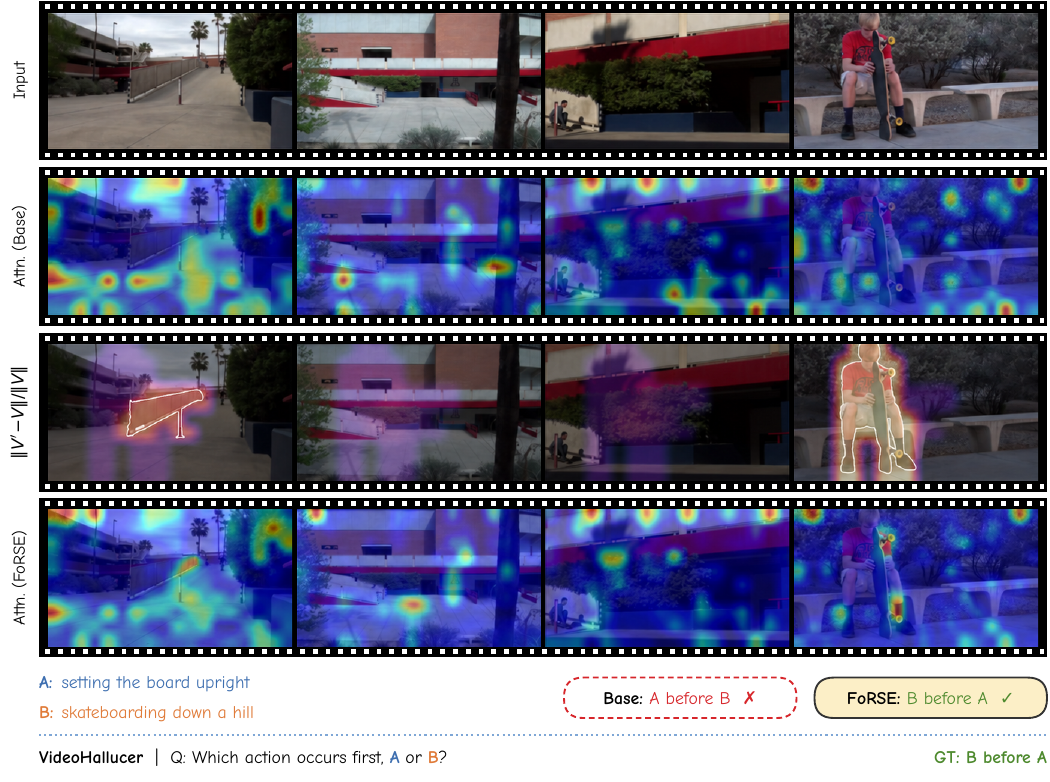}{Example 2.}
{The feature change covers the railing in the first frame and the person
setting the board upright in the last.}{fig:qual_2}

\qualpair
{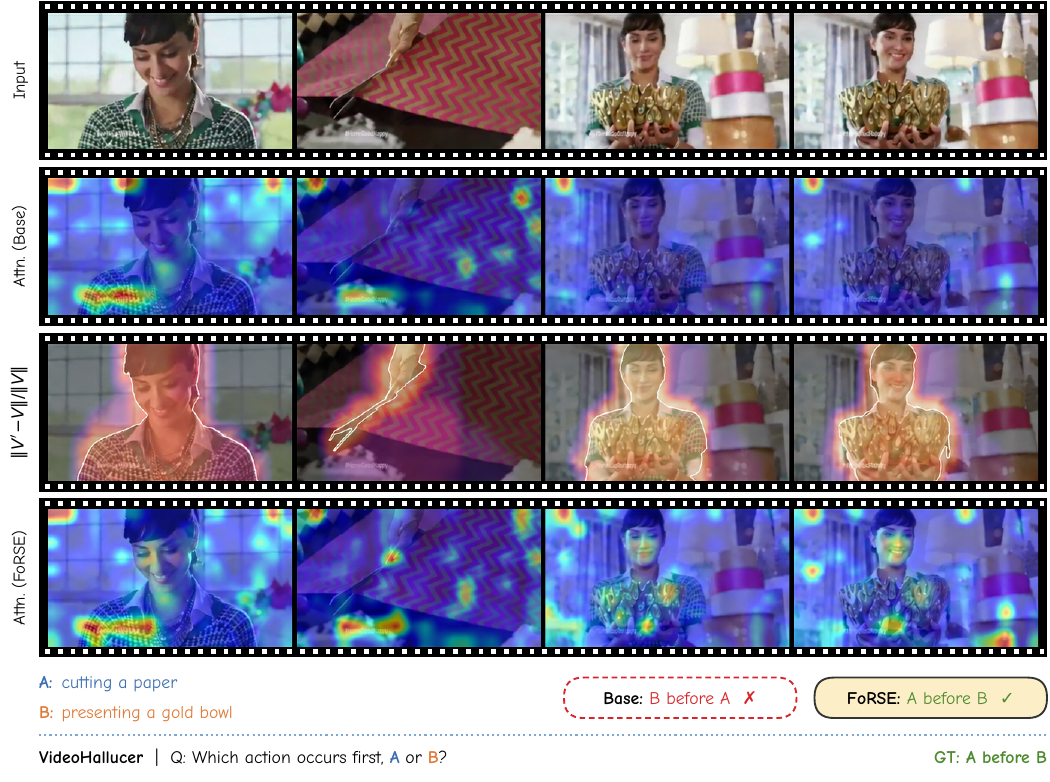}{Example 3.}
{The same video as \cref{fig:diag}, with the feature-change and \method{} attention rows
added. The change follows the person, the scissors, and the gold bowl.}{fig:qual_3}
{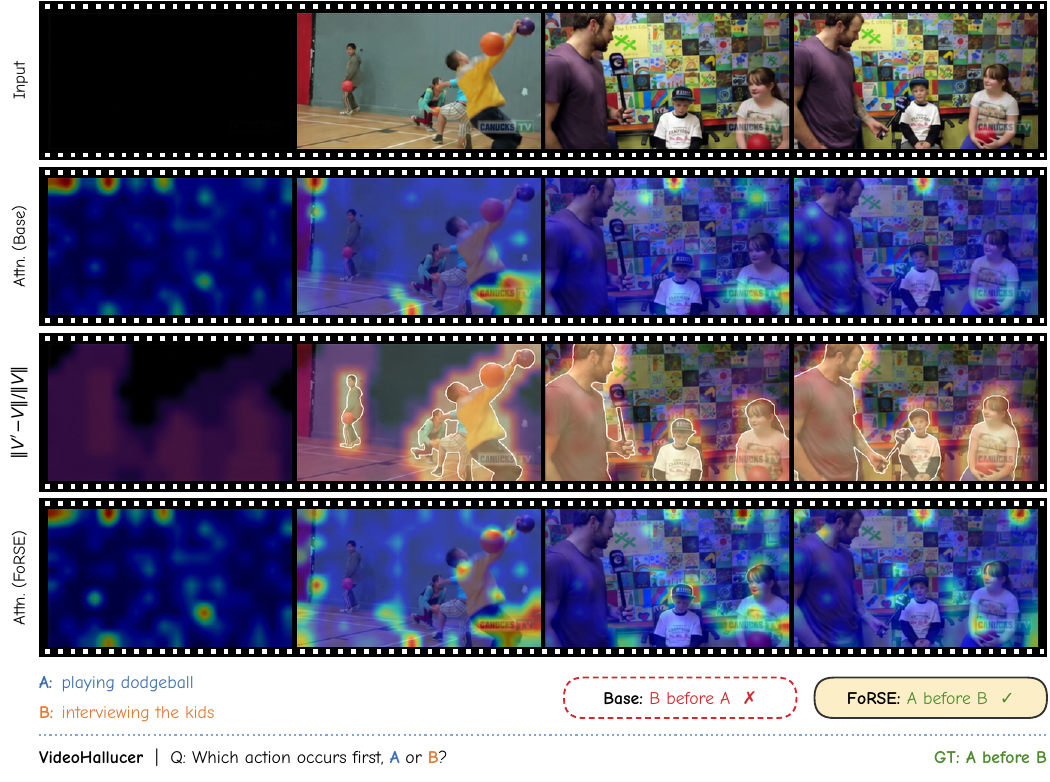}{Example 4.}
{The first sampled frame is black and receives almost no change; later
frames highlight the players and the people in the interview.}{fig:qual_4}

\qualfig
{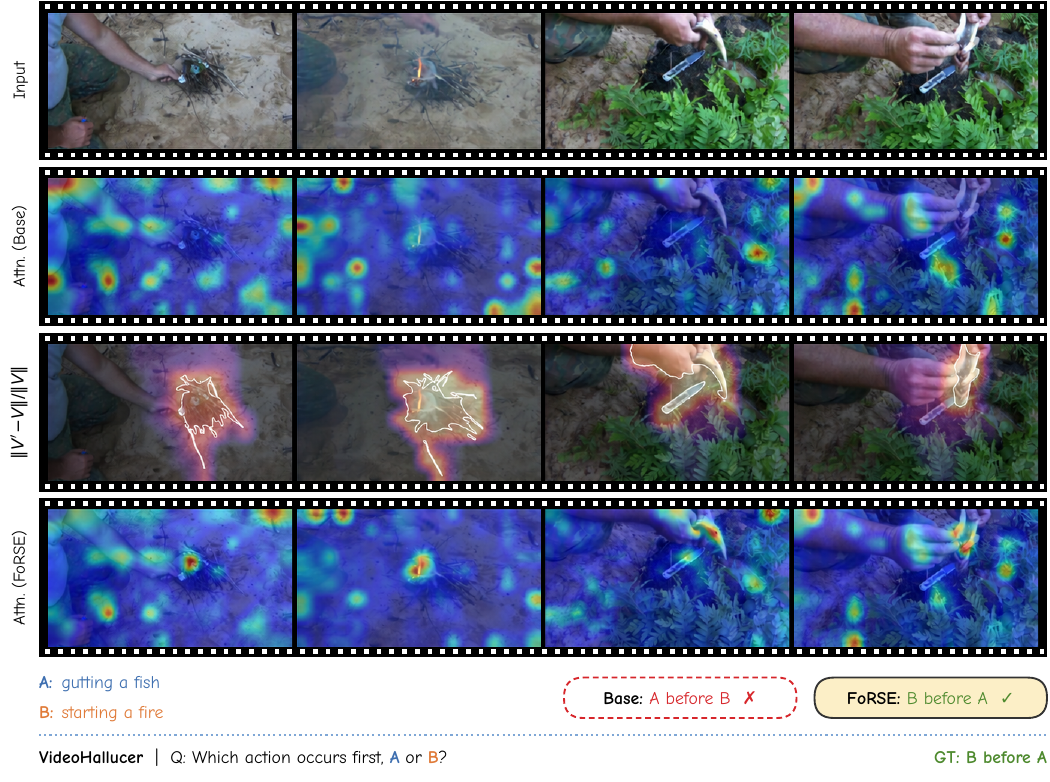}{Example 5.}
{The feature change concentrates on the fire and on the hands gutting the fish.}{fig:qual_5}

\clearpage

%

\end{document}